\documentclass[10pt,twocolumn,letterpaper]{article}

\usepackage[pagenumbers]{cvpr} % To force page numbers, e.g. for an arXiv version

\newcommand{\TODO}[1]{\textbf{\color{red}[TODO: #1]}}

\usepackage[dvipsnames]{xcolor}         % colors
\newcommand{\zirui}[1]{\textcolor{Brown}{[Zirui: #1]}}
\newcommand{\weikai}[1]{\textcolor{ForestGreen}{[Weikai: #1]}}
\newif\ifshownotes
\shownotestrue
\ifshownotes\else
  \renewcommand{\TODO}[1]{}
  
  \renewcommand{\zirui}[1]{}
  \renewcommand{\weikai}[1]{}
\fi

\usepackage{cuted}
\usepackage{capt-of}

\usepackage{multirow}

\usepackage{pgfplots}
\pgfplotsset{compat=1.18}
\definecolor{c3dblue}{HTML}{2A78D6}
\definecolor{c3dorange}{HTML}{EB6834}
\definecolor{c3daqua}{HTML}{1BAF7A}

\usepackage{pifont}

\definecolor{cvprblue}{rgb}{0.21,0.49,0.74}
\usepackage[pagebackref,breaklinks,colorlinks,allcolors=cvprblue]{hyperref}

\def\confName{CVPR}
\def\confYear{2027}

\title{Complete3D: Unified 3D Scene Reconstruction and Completion}

\author{
Zirui Wang$^{1}$ \quad Weikai Huang$^{2}$ \quad Jieyu Zhang$^{2}$ \\
Xiang Li$^{1}$ \quad James M. Rehg$^{1}$ \quad Zhongzheng Ren$^{3}$ \\[4pt]
{\small $^{1}$University of Illinois at Urbana-Champaign \quad
        $^{2}$University of Washington} \\
{\small $^{3}$University of North Carolina at Chapel Hill} \\[2pt]
{\small \url{https://complete-3d.github.io/}}
}

\begin{document}
\maketitle

\begingroup
\setlength{\stripsep}{5pt plus 1pt minus 1pt}
\setlength{\textfloatsep}{12pt plus 2pt minus 2pt}
\setlength{\dbltextfloatsep}{12pt plus 2pt minus 2pt}
\begin{strip}
    \centering
    \includegraphics[width=0.96\textwidth]{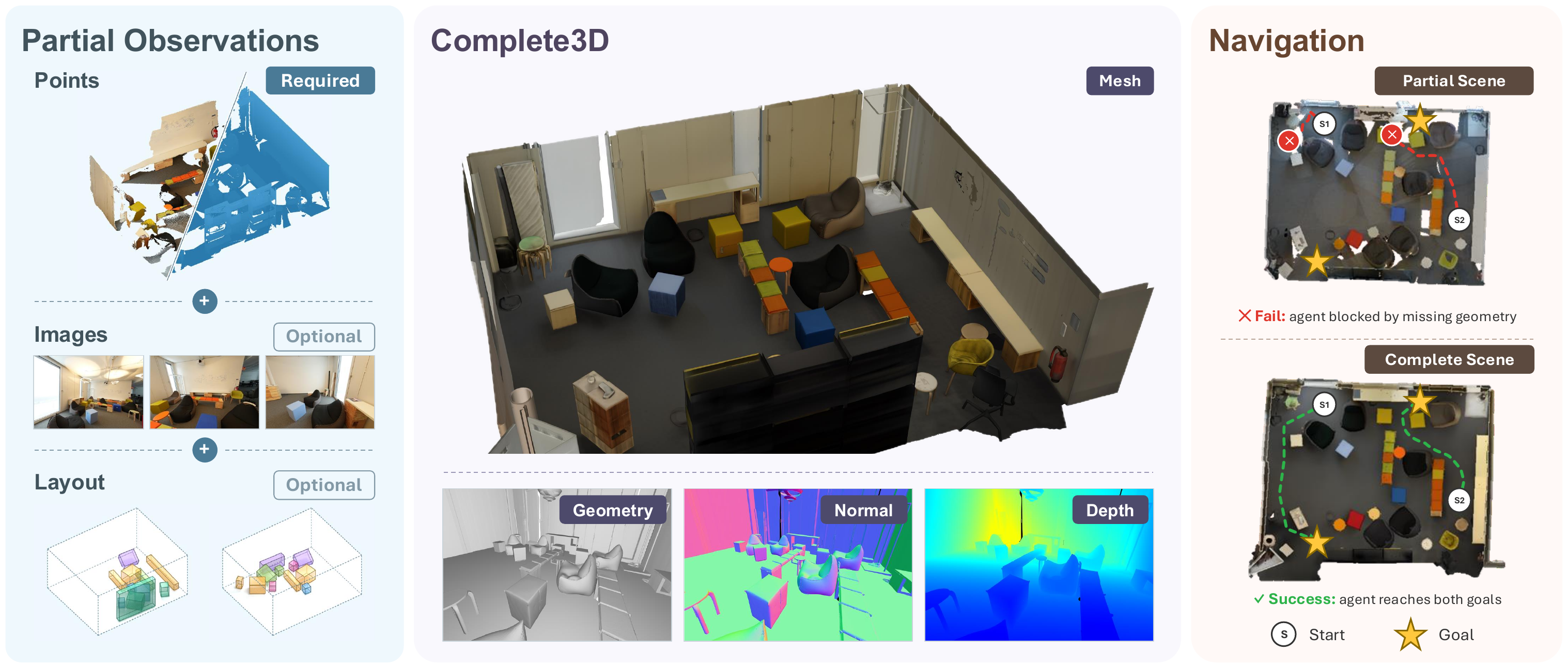}
    \captionof{figure}{
    We introduce \textbf{Complete3D}, a unified model for 3D scene reconstruction and completion from posed images, partial point clouds, and layouts. 
% \jr{highlight these inputs are not always needed, some are optional.} 
% Given captured or image-predicted point clouds, our model reconstructs 
% % \jr{use word "reconstruct" to be consistent with title, also fix the word in figure.} 
% observed scene structure while plausibly completing unobserved regions, 
% \jr{make a new sentence for following statement, highlight this as our motivation and justify why is our work important etc.} \zirui{Done.} 
Given captured or image-predicted point clouds, our model faithfully reconstructs observed scene structure while plausibly completing unobserved regions to produce textured scenes.
Such reconstructions support applications such as robot navigation, where missing surfaces can disrupt traversable paths and altered geometry can misrepresent obstacles in simulation.
% \jr{can we reduce the white space of this figure? }\zirui{Done}
}
    \label{fig:overview}
\end{strip}

\begin{abstract}
Robot simulation and embodied AI require complete, faithful 3D environments, yet occlusions and limited viewpoint coverage leave real-world captures incomplete. Reconstruction methods recover observed surfaces but offer limited completion, while completion methods risk altering observed geometry. We present Complete3D, a unified framework for reconstruction and completion from captured or image-predicted point clouds, with optional posed images and layout guidance. Complete3D combines three innovations. First, it integrates spatially aligned multimodal evidence to distinguish observed surfaces, observed free space, and unknown regions. Second, decoded-space preservation objectives constrain structure, geometry, and appearance generation in observation-supported regions while allowing learned priors to complete unknown space, without additional inference-time optimization. Third, privileged teacher–student adaptation uses predictions from richer observations to train on sparse real captures without treating incomplete scans as complete ground truth. Using image-predicted point clouds, Complete3D reduces observed-region Chamfer distance relative to GenRecon by 22.6\% on ScanNet++ and 44.4\% on Replica, while increasing unobserved-region recall by 7.1 and 7.2 percentage points, respectively. By enabling point-goal navigation in completed scenes, Complete3D turns incomplete captures into functional simulation environments for embodied AI. 
% \jr{I changed abs, double check it.}
\end{abstract}
\section{Introduction}
\label{sec:intro}

% Recovering a particular environment in 3D from a partial capture is a fundamental problem in computer vision, underpinning broad applications ranging from AR/VR, robotics to embodied AI and simulations.
% It requires both fidelity to the available observations and plausible completion beyond their coverage.
% Posed images, depth measurements, and laser scans reveal different parts of a scene, but leave surfaces hidden behind furniture or outside the sensor's field of view. 
% A useful scene representation must therefore infer missing content while retaining the geometry and spatial relationships supported by the capture.

Recovering complete and faithful 3D representations of real environments from partial captures is a fundamental challenge in computer vision, with applications in AR/VR, robotics, and embodied AI. Posed images, depth measurements, and laser scans provide complementary evidence about a scene, but occlusions and limited viewpoint coverage leave substantial regions unobserved. The central challenge is to infer plausible missing content while preserving the geometry, spatial relationships, and free space established by the observations. Achieving this balance is essential for turning incomplete captures into usable simulation environments in which embodied agents can navigate and interact.

% Reconstruction and completion offer complementary tools for this task.
% Multi-view geometry and depth fusion recover surfaces supported by image correspondences or measurements~\cite{schonberger2016structure,yao2018mvsnet,curless1996volumetric}, while feed-forward models provide geometric estimates directly from sparse images~\cite{wang2025vggt,wang2026vggtomega}.
% However, the observations alone do not determine unseen content.
% Recent advances in 3D generative models based completion, on the other hand, demonstrate the power of learned 3D priors trained on large scale synthetic datasets.
% For example, GenRecon~\cite{schmid2026genrecon} extends TRELLIS.2~\cite{xiang2026trellis2} to scenes through overlapping chunks conditioned on projected multi-view features, while patch-based approaches~\cite{li2026worldgrow,meng2025lt3sd,wu2024blockfusion} generate coherent scene extensions from existing spatial context.
% These advances make complete scene generation increasingly practical, motivating closer examination of how the generated geometry agrees with a particular capture.

Existing reconstruction and completion methods address complementary aspects of this challenge. Multi-view geometry and depth fusion recover surfaces supported by image correspondences or direct measurements~\cite{schonberger2016structure,yao2018mvsnet,curless1996volumetric}, while feed-forward models estimate geometry directly from sparse images~\cite{wang2025vggt,wang2026vggtomega}. However, the available observations alone cannot determine the content of unseen regions. Generative completion methods address this ambiguity through 3D priors learned from large-scale synthetic datasets. For example, GenRecon~\cite{schmid2026genrecon} extends TRELLIS.2~\cite{xiang2026trellis2} to scenes through overlapping chunks conditioned on projected multi-view features, while patch-based approaches~\cite{li2026worldgrow,meng2025lt3sd,wu2024blockfusion} generate coherent scene extensions from existing spatial context. 
These generative approaches extend reconstruction beyond directly observed surfaces by using learned priors to infer missing scene content.

% \jr{the transition broke here. make below paragraph connects to previous one. }\zirui{Revised.}
However, plausible completion does not necessarily imply fidelity to a particular capture.
Conditioning on partial observations alone may still allow generated geometry to alter observed surfaces or occupy known free space, motivating explicit mechanisms for preserving observation-supported regions during completion.
Partial point clouds and their observation rays provide geometric evidence for identifying these regions, complementing their role in anchoring generation to a captured scene~\cite{xia2026pointsto3d,hu2026axolotl3d}.
Point endpoints indicate observed surfaces, while observation rays establish free space, leaving the remaining regions unknown~\cite{dai2020sgnn,meng2026seen2scene}.
The challenge is therefore to use this evidence both to guide generation and to constrain its predictions in observed regions, while allowing plausible completion in unknown space. 

To this end, we present \textbf{Complete3D}, a generative scene reconstruction and completion framework that combines spatial evidence conditioning with observation-preserving supervision. 
To guide completion while identifying where observations should be preserved, we introduce a spatially aligned conditioning pathway that integrates partial point observations with optional posed multi-view images and scene layout boxes.
Point endpoints and observation rays encode observed surfaces and free space, while image features and layout boxes provide visual context and coarse spatial guidance. 
The resulting evidence conditions both structure and geometry generation, enabling the model to combine the available inputs while distinguishing observed regions from unknown space to be completed.

To encourage observation consistency beyond conditioning, we introduce preservation objectives that supervise decoded structure and geometry predictions in observed regions.
These objectives penalize surface disagreement and geometry introduced into observed free space, while leaving unknown regions to the learned generative prior. This encourages faithful reconstruction without additional inference-time optimization. 

We further introduce privileged teacher--student adaptation to bridge the gap between synthetic training scenes and real captures.
The teacher uses richer observations to generate scene predictions, which are filtered for consistency with real scans and used to supervise a student receiving sparser inputs.
Combined with complete synthetic supervision, this strategy adapts the model to real capture conditions without treating incomplete scans as complete scene targets.

We evaluate on held-out ScanNet++ scenes~\cite{yeshwanthliu2023scannetpp} and Replica~\cite{straub2019replica}, separating observed-region fidelity from unobserved-region completion under a common visibility mask. 
With estimated point clouds, Complete3D reduces overall Chamfer distance by 17.7\% and 39.2\% relative to GenRecon~\cite{schmid2026genrecon} on the two datasets, respectively.
Evaluation under a common visibility mask further shows lower observed-region Chamfer distance and higher unobserved-region precision and recall on both datasets.
% Together, these results demonstrate more faithful scene completion that Complete3D better reconstruct observed geometry while completing missing content more accurately and comprehensively.
Together, these results demonstrate that Complete3D achieves more faithful scene completion, better reconstructing observed geometry while completing missing content more accurately and comprehensively.
% \weikai{Emphasize preserved observations and faithful completion here, contrasted with GenRecon: GenRecon completes the scene but drifts from what was observed, while Complete3D keeps observed surfaces and free space and still completes unknown regions. Back it with Table~\ref{tab:split} numbers (observed CD, unobserved recall vs.\ GenRecon) instead of a generic ``consistently outperforms''.} 
% \zirui{Added.}

Furthermore, we demonstrate the utility of the reconstructed scenes as simulation environments for robot navigation, enabling embodied agents to operate in virtual counterparts of real spaces reconstructed from incomplete captures.

% Our contributions are:
% \begin{itemize}
%   \item We introduce Complete3D, a multi-modal framework that integrates visual observations, partial point clouds, and layout guidance for scene reconstruction and completion.
%   \item We develop decoded-space preservation objectives for structure and geometry generation, together with privileged teacher--student adaptation to improve observation consistency and adapt to real captures.
%   \item We demonstrate improvements in both observed-region fidelity and unobserved-region completion across varying input modalities and coverage levels, and evaluate the reconstructed scenes for robot navigation.
% \end{itemize}
\section{Related work}
\label{sec:related}

% \jr{this section is a bit too long, make it shorter. maybe at most 3/4 pages.}

\begin{figure*}[t]
  \centering
  \centering
    \includegraphics[width=0.94\textwidth]{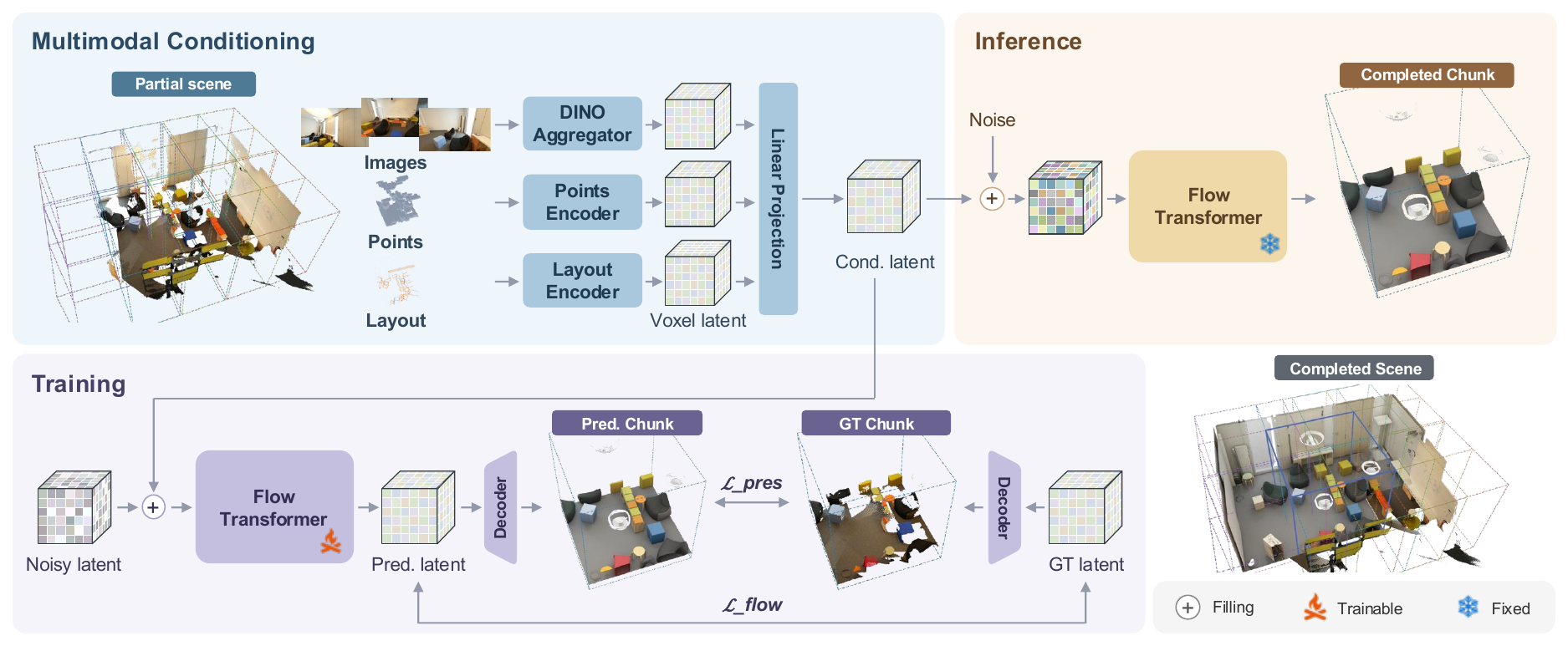}
  \caption{\textbf{Overview of Complete3D.} Partial point clouds, posed images, and layout boxes are encoded into spatially aligned features and fused to condition scene generation.
  During training, the flow transformer learns from complete scenes through flow matching.
  We additionally decode its predicted clean latent using a frozen decoder and apply preservation supervision within observation-supported regions, encouraging agreement with captured geometry and appearance while leaving unknown regions free for completion.
  At inference, the learned conditioning guides generation from noise to produce completed, textured scene chunks without additional preservation optimization or decoder evaluations during sampling. 
  % \jr{reduce white space in fig.}\zirui{Done}
  }
  \label{fig:method}
\end{figure*}

\noindent\textbf{3D scene reconstruction.}
% \jr{let's just make this "3D scene reconstruction", where you can talk about different input conditions (multiview+others), etc. Don't cite too many object reconstruction method, focus on scenes.}
Scene reconstruction recovers 3D environments from images, depth measurements, or their combination.
Classical pipelines rely on multi-view geometry~\cite{schonberger2016structure,schonberger2016pixelwise} and RGB-D fusion~\cite{newcombe2011kinectfusion,dai2017bundlefusion}.
Learning-based approaches predict scene geometry from posed images~\cite{murez2020atlas,sun2021neuralrecon,sayed2022simplerecon}, optimize neural scene representations~\cite{mildenhall2020nerf,kerbl2023gaussians,zhu2022niceslam}, or directly estimate geometry and cameras through feed-forward inference~\cite{wang2024dust3r,wang2025vggt,wang2026vggtomega}.
However, unseen regions remain underconstrained by the capture.
Generative methods address this ambiguity using learned 3D priors: SCube~\cite{ren2024scube} and GenRecon~\cite{schmid2026genrecon} condition scene generation on posed images, while concurrent WorldRecon~\cite{zhang2026worldrecon} additionally uses a predicted point scaffold.
Our work combines multi-modal geometric guidance with decoded-space preservation supervision to improve completion while maintaining fidelity to observed geometry.

\noindent\textbf{Observation-conditioned 3D completion.}
% \jr{this is way too long.}
Early scene completion methods predict missing geometry from depth images or partial scans using volumetric representations~\cite{song2017semantic,dai2018scancomplete}.
Learning from incomplete real captures further requires distinguishing unknown regions from observed free space, so that missing observations are not treated as empty geometry~\cite{dai2020sgnn}. Generative approaches model the ambiguity of unseen content through conditional sampling, using partial geometry and visual cues to guide completion~\cite{chu2023diffcomplete,cheng2023sdfusion,schaefer2025scdiff}.
Recent multi-modal methods extend this guidance to visibility, camera information, and spatial controls such as bounding boxes~\cite{hu2026axolotl3d,hunyuan2025omni}.
These conditions provide complementary constraints, while preserving existing content motivates latent inpainting and editing strategies that retain observed structure during generation~\cite{li2026voxhammer,xia2026pointsto3d}.
At scene scale, sparse voxel hierarchies enable generation and completion over larger spatial extents~\cite{ren2024xcube}.
Visibility-aware training further supports learning from incomplete real scans: Seen2Scene~\cite{meng2026seen2scene} distinguishes observed surfaces, observed free space, and unknown regions, and uses visibility-masked flow matching to learn scene geometry completion.

\noindent\textbf{Simulation data.}
% \jr{what's the diff compared to the 1st sub-section? you need to make this different. maybe you want to say simulation data or something else.}
Embodied learning and evaluation require diverse 3D environments with usable geometry and realistic appearance.
Artist-authored resources provide curated indoor scenes~\cite{kolve2017ai2thor,khanna2024hssd}, while procedural and learned generation scale environment creation through automated layouts, asset placement, and task-conditioned synthesis~\cite{deitke2022procthor,yang2024holodeck,xia2026sage}.
These approaches expand the diversity of simulation data, but do not necessarily reproduce a particular real environment.
Capture-based datasets such as Replica~\cite{straub2019replica} and HM3D~\cite{ramakrishnan2021hm3d} instead provide textured environments reconstructed from real spaces.
Extending this route to partial captures requires addressing missing surfaces and incomplete objects, which can affect traversability and obstacle representation in simulation.
Recent work combines reconstruction, object completion, and scene assembly to construct environments from observations~\cite{yang2025instascene,xia2026simrecon}.
Our work explores faithful scene completion as a means of turning incomplete captures into simulation environments, using robot navigation to assess their downstream utility.

% \jr{briefly discusss navigation, a short paragraph would be great, mainly to justify our baseline is reasonable.}

\noindent\textbf{Robot navigation.}
Point-goal navigation evaluates an agent's ability to reach a specified location in an unseen environment, commonly using success rate and success weighted by path length~\cite{anderson2018evaluation}.
Habitat~\cite{savva2019habitat} provides a standard simulation platform for this task, and DD-PPO~\cite{wijmans2020ddppo} establishes a strong learning-based baseline.
Depth-based policies also demonstrate cross-dataset generalization~\cite{savva2019habitat}, motivating our use of a frozen DD-PPO agent trained on Gibson~\cite{xia2018gibson}.
Evaluating the same policy on matched episodes in scans and reconstructed scenes allows us to assess their navigation utility without confounding the comparison with policy adaptation.

\section{Complete3D}
\label{sec:method}

We address 3D scene reconstruction and completion from heterogeneous partial observations, including posed RGB images, partial point clouds, and layout boxes.
Our goal is to generate a complete scene mesh with physically based materials that faithfully reconstructs observed geometry and appearance, leaving observed free space unoccupied and respecting the supplied spatial guidance.
For unobserved regions, the learned generative prior infers plausible geometry and appearance consistent with the available evidence.

Figure~\ref{fig:method} provides an overview of Complete3D.
We first describe how spatially aligned multi-modal evidence guides scene generation (Sec.~\ref{sec:guidance}).
We then introduce decoded-space preservation objectives to encourage consistency with the observations (Sec.~\ref{sec:preserve}).
Finally, we present privileged teacher--student adaptation to bridge the gap between synthetic training scenes and incomplete real captures (Sec.~\ref{sec:train}).
% \jr{can we have 3 subsections for each contribution?}

\subsection{Multi-modal guidance for scene generation}
\label{sec:guidance}

Images provide visual context, points supply geometric and visibility evidence, and layouts describe coarse spatial organization.
We encode these complementary inputs in a shared scene coordinate system to guide generation.

\noindent\textbf{Feature encoding.}
We represent partial point observations using an occupancy mask $o(x)$, a free-space mask $f(x)$ obtained by ray carving, and a reliability field $w(x)$ derived from observation support and confidence.
Together, these fields distinguish three spatial states:
\begin{equation}
  e(x)=
  \begin{cases}
    \text{observed surface}, & o(x)=1,\\
    \text{observed free},    & o(x)=0,\ f(x)=1,\\
    \text{unknown},          & o(x)=0,\ f(x)=0.
  \end{cases}
  \label{eq:field}
\end{equation}
The observed domain is $\Omega=\{x\mid o(x)=1 \lor f(x)=1\}$.
This representation distinguishes missing observations from evidence of empty space.
A structure encoder maps occupancy into geometric features, accompanied by free-space and reliability channels.
For visual features, we extract image features using a frozen DINOv3 backbone~\cite{simeoni2025dinov3} and aggregate their projections across posed views into a spatial feature grid $G$ using an IBRNet-style module ~\cite{schmid2026genrecon, niu2026worldsculpt, wang2021ibrnet}. The
module accepts a variable number of views and does not depend on their ordering.
Furthermore, layout boxes are rasterized as box-face occupancy $b(x)$ and encoded jointly with point occupancy.
Images thus provide visual context, while layouts supply coarse spatial guidance without being treated as measured surfaces.

\noindent\textbf{Multi-modal condition injection.}
We represent the available modalities as spatially aligned visual features $F_{\mathrm{DINO}}$, geometric evidence $F_{\mathrm{geo}}$, and layout evidence $F_{\mathrm{layout}}$.
Geometric evidence comprises surface occupancy, free space, and observation reliability, while layout evidence encodes rasterized box faces.
At the structure stage, we combine them as
\begin{equation}
  c = F_{\mathrm{DINO}}
  + \Phi(F_{\mathrm{geo}}, F_{\mathrm{layout}}),
  \label{eq:inject}
\end{equation}
where $\Phi$ jointly encodes point and layout occupancy, incorporates free-space and reliability channels, and projects the resulting features to the visual feature dimension.
The fused condition is injected into the structure transformer through per-block projections.
For geometry and material generation, we gather higher-resolution encoder features and occupancy/free-space evidence at active latent coordinates.
Missing modalities are handled by zeroing their inputs, with unavailable branches contributing no features.

\subsection{Observation-preserving learning}
\label{sec:preserve}
Multi-modal conditioning guides scene generation, but the generative prior may still alter observed surfaces or introduce geometry in observed free space.
We therefore introduce a unified preservation objective for structure, geometry, and material generation, supervising decoded predictions wherever observations provide reliable evidence.
Unknown regions receive no preservation penalty.

Applying supervision in decoded space avoids requiring partial and complete inputs to share latent features, which may differ even when their geometry agrees~\cite{yan2026lascomp}.
For each stage, let $\hat{y}=D(\hat{z}_0)$ denote the predicted clean latent decoded through its frozen decoder, and let $y$ denote the corresponding supervision target.
We define
\begin{equation}
  \mathcal{L}_{\mathrm{pres}}
  =
  \sum_{x\in\Omega_{\mathrm{obs}}}
  w(x)\,\ell\bigl(\hat{y}(x),y(x)\bigr),
  \label{eq:pres}
\end{equation}
where $\Omega_{\mathrm{obs}}$ denotes the stage-specific observation-supported domain, $w(x)$ weights supervision by reliability, and $\ell$ measures disagreement in the decoded representation.
Partial evidence determines where preservation applies, while target values come from complete references or available real observations.
Gradients propagate through the frozen decoders to train the generators.

The overall training objective combines flow matching and preservation:
\begin{equation}
  \mathcal{L}
  =
  \mathcal{L}_{\mathrm{FM}}
  +
  \lambda\,\mathcal{L}_{\mathrm{pres}},
  \label{eq:total}
\end{equation}
with each term evaluated on the data for which its supervision is available.
Preservation is applied only at low noise levels, where decoded clean estimates are more reliable.
This encourages observation consistency while retaining the learned completion prior, without additional inference-time optimization.
Stage-specific targets, losses, masks, and noise gating are detailed in the supplements.

\begin{table*}[t]
\centering
\begin{minipage}[t]{0.60\textwidth}
\vspace{0pt}
\centering
{\footnotesize\textbf{(a) Scene reconstruction and completion from 8 views}}\\[5pt]
\resizebox{\linewidth}{!}{%
\begin{tabular}{l cccccc}
\toprule
Method & CD $\downarrow$ & F@10 $\uparrow$ & NC $\uparrow$ & Compl. $\uparrow$ & D-RMSE $\downarrow$ & N-Ang. $\downarrow$ \\
\midrule
\multicolumn{7}{l}{\textit{ScanNet++}} \\
DA3~\cite{lin2026depthanything3} & 0.1197 & 0.679 & 0.661 & 0.833 & 0.332 & 29.05 \\
VGGT-$\Omega$~\cite{wang2026vggtomega} & 0.1192 & 0.688 & 0.673 & 0.835 & 0.347 & 28.76 \\
LingBot-Map~\cite{chen2026lingbotmap} & 0.1462 & 0.572 & 0.614 & 0.838 & 0.385 & 31.29 \\
% FineRecon~\cite{stier2023finerecon} & 0.2337 & 0.494 & 0.595 & 0.652 & 0.433 & 27.43 \\
Murre~\cite{guo2025murre} & 0.1905 & 0.615 & 0.594 & 0.735 & 0.536 & 35.69 \\
GenRecon~\cite{schmid2026genrecon} & 0.0916 & 0.793 & 0.761 & 0.978 & 0.277 & 17.64 \\
\textbf{Complete3D (Esti.)} & \underline{0.0754} & \underline{0.856} & \underline{0.777} & \underline{0.980} & \underline{0.231} & \underline{16.62} \\ % src: Complete3D-TS (complete3dd48full_10k_pts_img_val_8views; results/paper_tab2_val50_8views.csv, rebuild 11808145). Reverted 2026-11-12 (user: "change back to original number with TS results ... park the XAttn design"); XAttn-v3-TS was 0.0853 / 0.829 / 0.762 / 0.978 / 0.274 / 18.65
\textbf{Complete3D (P.C. Prior)} & \textbf{0.0626} & \textbf{0.886} & \textbf{0.817} & \textbf{0.986} & \textbf{0.171} & \textbf{12.97} \\ % src: same, sensor depth (complete3dd48full_10k_sensor_val_8views)
\midrule
\multicolumn{7}{l}{\textit{Replica}} \\
DA3 & 0.0925 & \underline{0.850} & 0.760 & 0.922 & 0.289 & 20.12 \\
VGGT-$\Omega$ & 0.0999 & 0.822 & 0.726 & 0.917 & 0.282 & 23.18 \\
LingBot-Map & 0.1225 & 0.737 & 0.687 & 0.924 & 0.349 & 26.32 \\
% FineRecon & 0.4370 & 0.271 & 0.480 & 0.632 & 0.611 & 24.13 \\
Murre & 0.2454 & 0.606 & 0.591 & 0.885 & 0.739 & 34.87 \\
GenRecon & 0.1065 & 0.753 & 0.757 & 0.971 & 0.339 & 12.94 \\
\textbf{Complete3D (Esti.)} & \underline{0.0648} & 0.839 & \underline{0.813} & \underline{0.991} & \underline{0.273} & \underline{11.68} \\ % src: Complete3D-TS (complete3dd48full_10k_pts_img_8views; results/paper_tab_replica_8views.csv, rebuild 11808145)
\textbf{Complete3D (P.C. Prior)} & \textbf{0.0516} & \textbf{0.875} & \textbf{0.857} & \textbf{0.994} & \textbf{0.148} & \textbf{8.48} \\ % src: same, sensor depth (complete3dd48full_10k_sensor_8views)
\bottomrule
\end{tabular}%
}
\end{minipage}
\hfill
\begin{minipage}[t]{0.38\textwidth}
\vspace{0pt}
\centering
{\footnotesize\textbf{(b) Input coverage robustness}}\\[5pt]
\begin{tikzpicture}
\begin{axis}[
  width=\linewidth, height=0.95\linewidth,
  xmode=log, log basis x=2, xmin=3.5, xmax=36,
  xtick={4,8,16,32}, xticklabels={4,8,16,32}, xminorticks=false,
  ymin=0.05, ymax=0.21,
  ytick={0.06,0.08,0.10,0.12,0.14,0.16,0.18,0.20},
  scaled y ticks=false,
  yticklabel style={/pgf/number format/fixed, /pgf/number format/precision=2, /pgf/number format/fixed zerofill},
  xlabel={Number of input views},
  ylabel={Chamfer distance (m) $\downarrow$},
  label style={font=\footnotesize},
  tick label style={font=\scriptsize},
  tick pos=left,
  ymajorgrids,
  grid style={line width=0.2pt, black!12},
  axis line style={black!45},
  tick style={black!45},
  legend style={
    font=\scriptsize,
    draw=none,
    fill=white,
    fill opacity=0.85,
    text opacity=1,
    at={(0.98,0.97)},
    anchor=north east,
    row sep=-1pt
  },
  legend cell align=left,
]
% (b) unchanged at the user's request (2026-11-12): the two Complete3D curves are still Complete3D-PreserveLoss (D41 B), results/paper_tab_views_val50.csv
\addplot[c3dblue, line width=1.2pt, mark=*, mark size=1.9pt, mark options={fill=c3dblue, draw=white, line width=0.4pt}] coordinates {(4,0.1020) (8,0.0823) (16,0.0740) (32,0.0718)};
\addlegendentry{Complete3D (Esti.)}
\addplot[c3dblue, line width=1.2pt, dashed, mark=*, mark size=1.9pt, mark options={solid, fill=white, draw=c3dblue, line width=0.8pt}] coordinates {(4,0.0842) (8,0.0688) (16,0.0657) (32,0.0646)};
\addlegendentry{Complete3D (P.C. Prior)}
\addplot[c3dorange, line width=0.9pt, mark=square*, mark size=1.7pt, mark options={fill=c3dorange, draw=white, line width=0.4pt}] coordinates {(4,0.1149) (8,0.0916) (16,0.0822) (32,0.0772)};
\addlegendentry{GenRecon}
\addplot[c3daqua, line width=0.9pt, mark=triangle*, mark size=2.3pt, mark options={fill=c3daqua, draw=white, line width=0.4pt}] coordinates {(4,0.1935) (8,0.1192) (16,0.0831) (32,0.0775)};
\addlegendentry{VGGT-$\Omega$}
\end{axis}
\end{tikzpicture}
\end{minipage}
\caption{\textbf{Scene reconstruction and completion under partial observations.} (a) Results from 8 input views on ScanNet++ and Replica. Complete3D uses point clouds estimated with VGGT-$\Omega$ (Esti.) or sensor-derived point cloud priors (P.C. Prior). Best results are bold and second-best underlined.  (b) Effect of input coverage on ScanNet++, measured by CD with 4, 8, 16, and 32 input views. CD is in meters.}
\label{tab:recon}
\end{table*}

\subsection{Real-capture adaptation}
\label{sec:train}

Complete synthetic scenes provide supervision for both reconstruction and completion, but differ from real captures
in geometry and observation quality.
We bridge this gap through privileged teacher--student learning, without treating incomplete real scans as complete scene targets.

\noindent\textbf{Privileged teacher targets.}
Real captures differ from synthetic training scenes, but their incompleteness prevents direct use as complete scene targets.
We therefore use a synthetic-trained teacher to generate latent pseudo-targets from richer evidence than is available to the student, including additional views, denser scan observations, and layout guidance.
We retain predictions that agree with the observed scan geometry.
Real scans thus provide conditioning and consistency checks, while accepted teacher predictions supply completion targets.

\noindent\textbf{Student adaptation.}
Initialized from the synthetic-trained model, the student learns from weaker, test-like observations using an equal mixture of synthetic and real chunks.
Synthetic chunks retain complete supervision, while real chunks provide teacher-generated latent targets and available observation-preserving supervision under Eq.~\eqref{eq:total}.
This transfers the teacher's predictions under richer evidence to sparse-input generation while retaining the completion prior learned from synthetic scenes.
The stage-specific supervision, evidence configurations, filtering criteria, and optimization settings are detailed in supplements.
\begin{figure*}[t]
\centering
\setlength{\tabcolsep}{1pt}
\renewcommand{\arraystretch}{0.5}
\scriptsize
\includegraphics[width=0.94\textwidth,trim=0 2bp 0 18bp,clip]{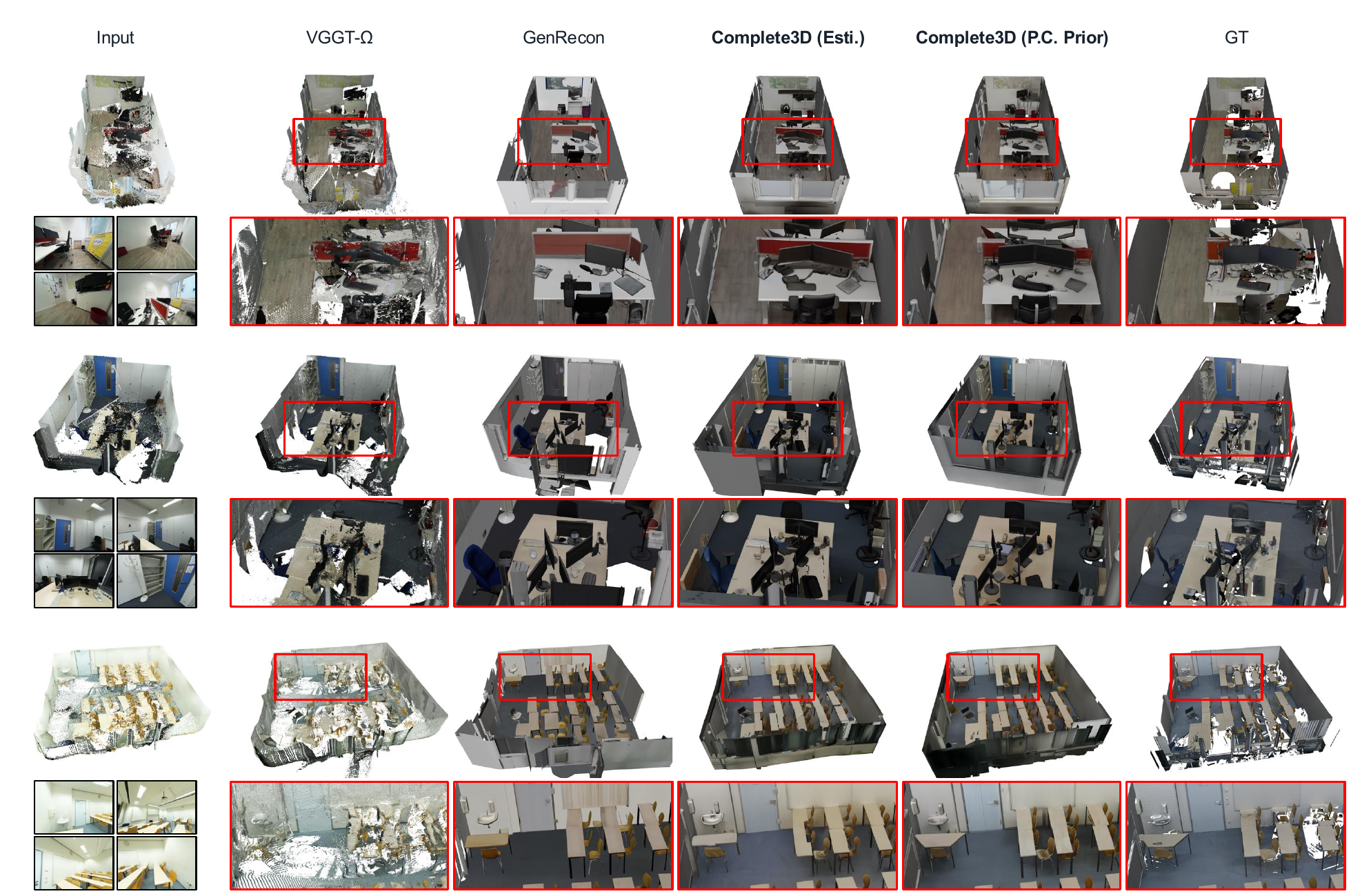}
\caption{\textbf{Qualitative comparison.} We show identical views of the input, baseline outputs, Complete3D, and reference geometry. 
% \weikai{(1) Highlight/zoom where GenRecon alters observed geometry and Complete3D preserves it. (2) Show the same scene with 8 and 32 input views, and state the view count in the caption.}
}
\label{fig:qualitative}
\end{figure*}

\section{Experiments}
\label{sec:results}

\subsection{Experimental setup}
\label{sec:setup}

\noindent\textbf{Datasets.}
We train Complete3D on synthetic indoor scenes from SAGE-10k~\cite{xia2026sage} and HSSD~\cite{khanna2024hssd}, constructing partial observations as described in supplements.
We evaluate on all 50 scenes from the official ScanNet++ validation split~\cite{yeshwanthliu2023scannetpp} and all 17 scenes from Replica~\cite{straub2019replica}.
We use only the ScanNet++ training split for real-capture adaptation, hold out all ScanNet++ validation scenes throughout training, and use Replica exclusively for evaluation.
ScanNet++ provides posed images and laser-scanned reference geometry, while Replica provides scene meshes from which views are rendered along navigation trajectories. For both datasets, we use 32 posed input views per scene for reconstruction and 8 views for completion. For Replica, we additionally render 16 held-out views per scene for image-space evaluation. Where layout conditioning is evaluated, boxes are derived from ground-truth instance annotations and explicitly identified as oracle inputs.

\noindent\textbf{Baselines.}
We compare against feed-forward reconstruction methods Depth Anything~3~\cite{lin2026depthanything3}, VGGT-$\Omega$~\cite{wang2026vggtomega} and LingBot-Map~\cite{chen2026lingbotmap}. 
For these methods, depth predictions from all feed-forward reconstruction methods are integrated into TSDF meshes using the provided camera poses. 
We also include Murre~\cite{guo2025murre}, which uses SfM-guided diffusion to predict multi-view depths before TSDF fusion. 
For native generative reconstruction, we compare against our backbone GenRecon~\cite{schmid2026genrecon}, conditioned on images alone.
All baselines follow the input-view budget of the corresponding task.

\noindent\textbf{Metrics.}
For reconstruction, we evaluate both 2D fidelity and 3D geometric quality of the 3D mesh
results, following ~\cite{schmid2026genrecon}. For geometry quality, we report the Chamfer Distance (CD) and F-score at 10\,cm, and normal consistency (NC) to quantify the overall shape quality. In 2D, we report geometric errors (MAE, RMSE, AbsRel, SqRel, angular normal error), perceptual/semantic metrics (LPIPS, CLIP), and completeness over valid pixels only.

For completion, we additionally evaluate observed and unobserved regions separately using a common visibility mask constructed from the eight input views.
A reference surface sample is observed if it is visible as the first surface along a ray from at least one input view; otherwise, it is unobserved.
Each predicted sample inherits the region label of its nearest reference sample.
We report CD, precision, and recall within each region to distinguish reconstruction of observed surfaces from completion beyond the input coverage.

\noindent\textbf{Implementation details.}
We initialize Complete3D from GenRecon\cite{schmid2026genrecon}'s checkpoints at $512^3$ output resolution and optimize rank-8 LoRA adapters and conditioning modules, keeping the remaining backbone and VAE decoders frozen.
Training uses AdamW with a global batch size of 16 across four GPUs.
The structure and geometry generators are trained for 20k steps each, followed by 10k steps of structure-stage adaptation using teacher-generated targets from real training captures.
Inference uses 12 flow-matching steps per stage and takes approximately three minutes per scene on a single GPU.
Architecture, data augmentation, optimization, and post-processing settings are detailed in supplements.

% Replace the supplied Main Results and Ablation Study sections with this file.
% Keep Experimental Setup before it and Robot Navigation after it.
% Requires booktabs and graphicx. All experiment values are placeholders.
% Fill results before writing conclusions or applying best/second-best formatting.

\begin{table*}[t]
  \centering\footnotesize
  \caption{\textbf{Observed-region fidelity vs. unobserved-region completion.} Results from 8 input views on ScanNet++ and Replica under a common visibility mask. CD is in meters; precision and recall use a 10\,cm threshold.}
  \label{tab:split}
  \begin{tabular}{l c c ccc c ccc}
  \toprule
   & Overall & & \multicolumn{3}{c}{Observed} & & \multicolumn{3}{c}{Unobserved} \\
  \cmidrule{2-2}\cmidrule{4-6}\cmidrule{8-10}
  Method & CD $\downarrow$ & & CD $\downarrow$ & Precision $\uparrow$ & Recall $\uparrow$ & & CD $\downarrow$ & Precision $\uparrow$ & Recall $\uparrow$ \\
  \midrule
  \multicolumn{10}{l}{\emph{ScanNet++}} \\
  DA3~\cite{lin2026depthanything3} & 0.1197 & & 0.0846 & 0.775 & 0.712 & & 0.1890 & \underline{0.792} & 0.346 \\
  VGGT-$\Omega$~\cite{wang2026vggtomega} & 0.1192 & & 0.0851 & 0.768 & 0.732 & & 0.1850 & 0.789 & 0.342 \\
  LingBot-Map~\cite{chen2026lingbotmap} & 0.1462 & & 0.1142 & 0.678 & 0.578 & & 0.2060 & 0.726 & 0.321 \\
  % FineRecon~\cite{stier2023finerecon} & 0.2337 & & 0.1910 & 0.802 & 0.420 & & 0.3195 & 0.741 & 0.257 \\
  Murre~\cite{guo2025murre} & 0.1905 & & 0.1696 & 0.794 & 0.603 & & 0.2591 & 0.725 & 0.278 \\
  GenRecon~\cite{schmid2026genrecon} & 0.0916 & & 0.0730 & 0.799 & 0.830 & & 0.1070 & 0.751 & 0.797 \\
  \textbf{Complete3D (Esti.)} & \underline{0.0754} & & \underline{0.0565} & \underline{0.833} & \underline{0.925} & & \underline{0.0934} & 0.787 & \underline{0.868} \\
  \textbf{Complete3D (P.C. Prior)} & \textbf{0.0626} & & \textbf{0.0427} & \textbf{0.840} & \textbf{0.980} & & \textbf{0.0831} & \textbf{0.800} & \textbf{0.918} \\
  \midrule
  \multicolumn{10}{l}{\emph{Replica}} \\
  DA3 & 0.0923 & & \textbf{0.0311} & \textbf{0.986} & \underline{0.966} & & 0.1951 & \textbf{0.954} & 0.355 \\
  VGGT-$\Omega$ & 0.0999 & & 0.0403 & \underline{0.949} & 0.931 & & 0.1972 & \underline{0.925} & 0.361 \\
  LingBot-Map & 0.1226 & & 0.0640 & 0.854 & 0.832 & & 0.2158 & 0.858 & 0.328 \\
  % FineRecon & 0.4373 & & 0.3788 & 0.704 & 0.218 & & 0.5179 & 0.769 & 0.141 \\
  Murre & 0.2454 & & 0.1868 & 0.815 & 0.608 & & 0.3447 & 0.813 & 0.288 \\
  GenRecon & 0.1065 & & 0.0987 & 0.800 & 0.759 & & 0.1046 & 0.802 & 0.699 \\
  \textbf{Complete3D (Esti.)} & \underline{0.0648} & & 0.0549 & 0.834 & 0.909 & & \underline{0.0806} & 0.817 & \underline{0.771} \\
  \textbf{Complete3D (P.C. Prior)} & \textbf{0.0516} & & \underline{0.0389} & 0.834 & \textbf{0.983} & & \textbf{0.0706} & 0.834 & \textbf{0.833} \\
  \bottomrule
  \end{tabular}
\end{table*}

\subsection{Main results}
\label{sec:main}

\noindent\textbf{Overall geometric quality.}
We first present the results of scene reconstruction and completion on ScanNet++ and Replica with 8 posed input views. 
Based on Table~\ref{tab:recon}(a), both Complete3D variants improve over GenRecon on all six reported metrics on both datasets.
Table~\ref{tab:recon}(b) examines how geometric quality changes with input coverage on ScanNet++.
Reducing the number of input views from 32 to 8 increases Chamfer Distance by 14.6\% for Complete3D (Esti.) and 6.5\% for Complete3D (P.C.\ Prior), compared with 18.7\% for GenRecon and 53.8\% for VGGT-$\Omega$. 
Furthermore, Fig.~\ref{fig:qualitative} shows that Complete3D produces scenes that more closely match the ground-truth meshes in overall geometry. 
The close-ups highlight differences in the observed regions, where Complete3D preserves local structures that GenRecon reshapes in these examples. 
Together, these results suggest that explicit geometric evidence and the learned completion prior complement each other under sparse observations, helping Complete3D preserve observed geometry while completing the scene.

\noindent\textbf{Observed and unobserved regions.}
To separate reconstruction fidelity from completion beyond the input coverage, we evaluate observed and unobserved reference regions under a common visibility mask computed from the eight input views.
As shown in Table~\ref{tab:split}, feed-forward reconstruction methods with TSDF fusion ~\cite{lin2026depthanything3, wang2026vggtomega} achieve unobserved recall of only around 0.35 on both datasets, reflecting the limited ability of depth fusion to recover geometry beyond the input coverage.
\cite{schmid2026genrecon} substantially improves completion through its generative prior, but image conditioning alone does not explicitly enforce agreement with observed geometry.
Both Complete3D variants achieve lower observed CD and higher unobserved precision and recall than GenRecon on both datasets, indicating that improved completion does not come at the expense of reconstruction fidelity.
These joint improvements are consistent with explicit geometric evidence and preservation supervision anchoring generation to observed regions while allowing the learned prior to complete unknown space.
% \weikai{This paragraph only defines the metrics; add the analysis and make it the main takeaway vs.\ GenRecon. TSDF baselines are faithful but incomplete (high observed precision, unobserved recall $\approx$0.35); GenRecon completes (unobserved recall $\approx$0.80) but loses observed fidelity (Replica observed CD 0.099); Complete3D preserves the observations and completes faithfully.} \zirui{Added}

\begin{table*}[t]
\centering
\begin{minipage}[t]{0.39\textwidth}
\vspace{0pt}
\centering
{\footnotesize\textbf{(a) Multi-modal guidance}}\\[5pt]
\footnotesize
\setlength{\tabcolsep}{3pt}
\resizebox{\linewidth}{!}{%
\begin{tabular}{ccc cccc}
\toprule
Images & Points & Layouts & CD $\downarrow$ & F@10 $\uparrow$ & Obs. F $\uparrow$ & Unobs. F $\uparrow$ \\
\midrule
$\checkmark$ & $\times$ & $\times$ & 0.0789 & 0.847 & 0.868 & 0.801 \\
$\times$ & $\checkmark$ & $\times$ & 0.0931 & 0.795 & 0.812 & 0.756 \\
$\checkmark$ & $\checkmark$ & $\times$ & \underline{0.0754} & \underline{0.856} & \underline{0.874} & \underline{0.818} \\
$\times$ & $\checkmark$ & $\checkmark$ & 0.0831 & 0.829 & 0.843 & 0.797 \\
$\checkmark$ & $\checkmark$ & $\checkmark$ & \textbf{0.0731} & \textbf{0.866} & \textbf{0.882} & \textbf{0.830} \\
\bottomrule
\end{tabular}%
}
\end{minipage}
\hfill
\begin{minipage}[t]{0.59\textwidth}
\vspace{0pt}
\centering
{\footnotesize\textbf{(b) Preservation learning and adaptation}}\\[5pt]
\footnotesize
\setlength{\tabcolsep}{3pt}
\resizebox{\linewidth}{!}{%
\begin{tabular}{l cc cccc ccc}
\toprule
& \multicolumn{2}{c}{Configuration} & \multicolumn{4}{c}{Geometry} & \multicolumn{3}{c}{Appearance} \\
\cmidrule(lr){2-3}\cmidrule(lr){4-7}\cmidrule(lr){8-10}
Stage & Pres. & Adapt. & CD $\downarrow$ & F@10 $\uparrow$ & Obs. F $\uparrow$ & Unobs. F $\uparrow$ & PSNR $\uparrow$ & SSIM $\uparrow$ & LPIPS $\downarrow$ \\
\midrule
\multirow{3}{*}{Structure}
& $\times$ & $\times$ & 0.0854 & 0.819 & 0.841 & 0.794 & -- & -- & -- \\
& $\checkmark$ & $\times$ & 0.0830 & 0.827 & 0.846 & 0.806 & -- & -- & -- \\
& $\checkmark$ & $\checkmark$ & 0.0760 & 0.852 & 0.872 & 0.822 & 12.16 & 0.695 & 0.532 \\
\midrule
\multirow{2}{*}{Geo. \& Mat.}
& $\checkmark$ & $\times$ & 0.0762 & 0.852 & 0.872 & 0.822 & -- & -- & -- \\
& $\checkmark$ & $\checkmark$ & 0.0754 & 0.856 & 0.876 & 0.825 & 16.80 & 0.759 & 0.516 \\
\bottomrule
\end{tabular}%
}
\end{minipage}

\caption{\textbf{Ablation studies.}
(a) Effect of multi-modal guidance with fixed model and sampling settings; layout boxes are oracle inputs.
(b) Effects of preservation learning (Pres.) and teacher--student adaptation (Adapt.). Structure variants share the same downstream geometry and material generators; geometry and material variants share identical cached structure outputs.
CD is in meters; all F-scores use a 10\,cm threshold.}
\label{tab:ablation}
\end{table*}

\noindent\textbf{Real-world scene completion.}
We additionally evaluate scene completion from real partial laser scans without image conditioning.
We assess raw generated meshes separately from an observation-preserving assembly that retains the input scan and adds generated geometry only in unknown regions.
Figure~\ref{fig:real_completion} shows assembled results for three scenes, illustrating completion of missing geometry from partial scan inputs alone.

\begin{figure}[t]
\centering
{\footnotesize Partial scan input}\\[1pt]
\includegraphics[width=0.325\linewidth]{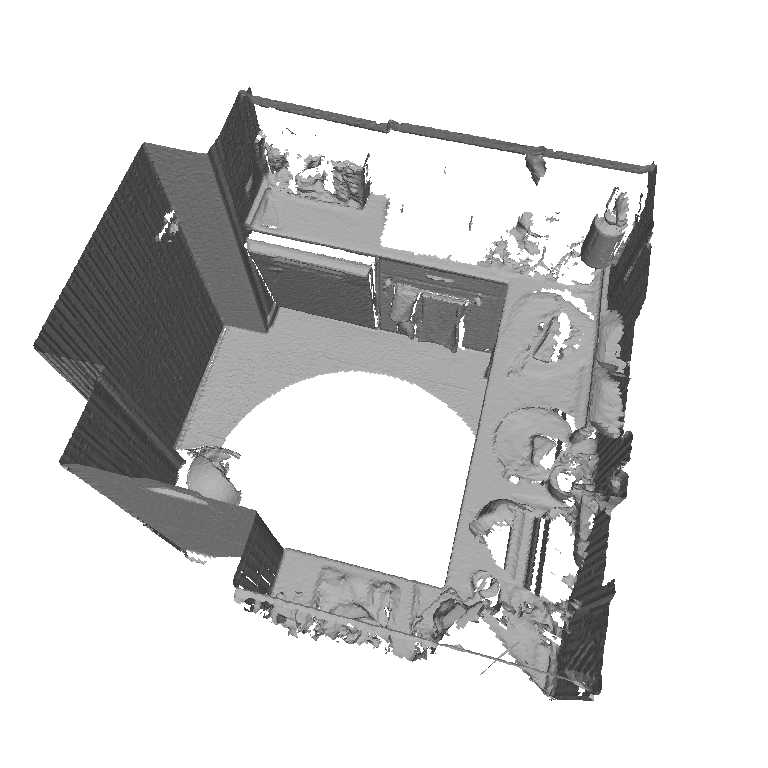}\hfill%
\includegraphics[width=0.325\linewidth]{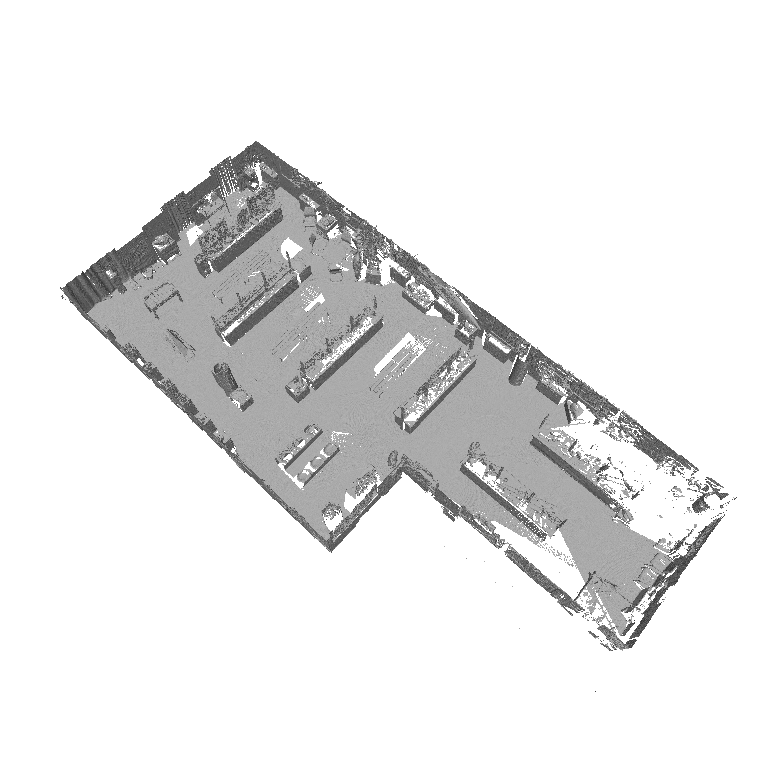}\hfill%
\includegraphics[width=0.325\linewidth]{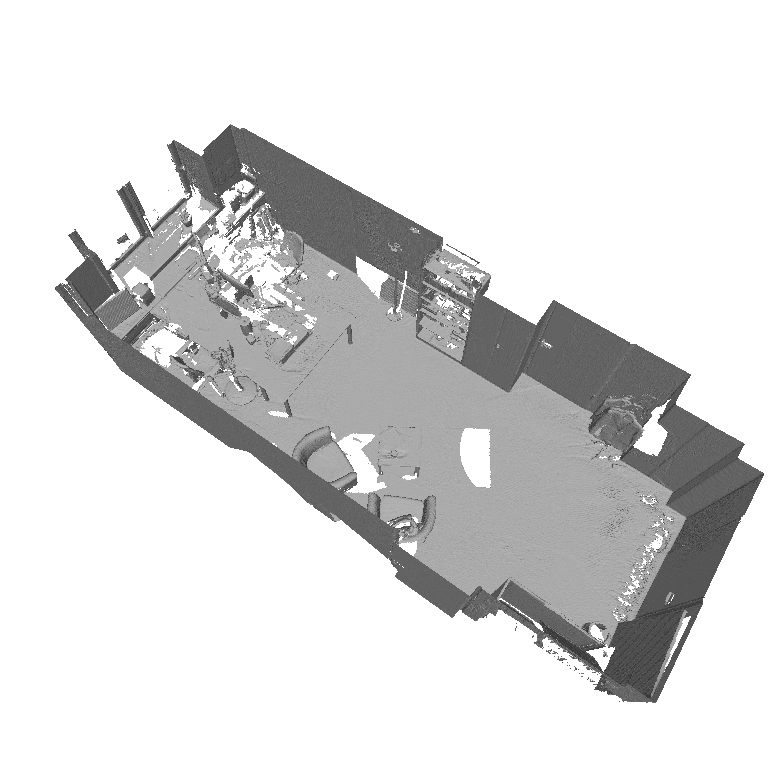}\\[1pt]
{\footnotesize Completed scene}\\[1pt]
\includegraphics[width=0.325\linewidth]{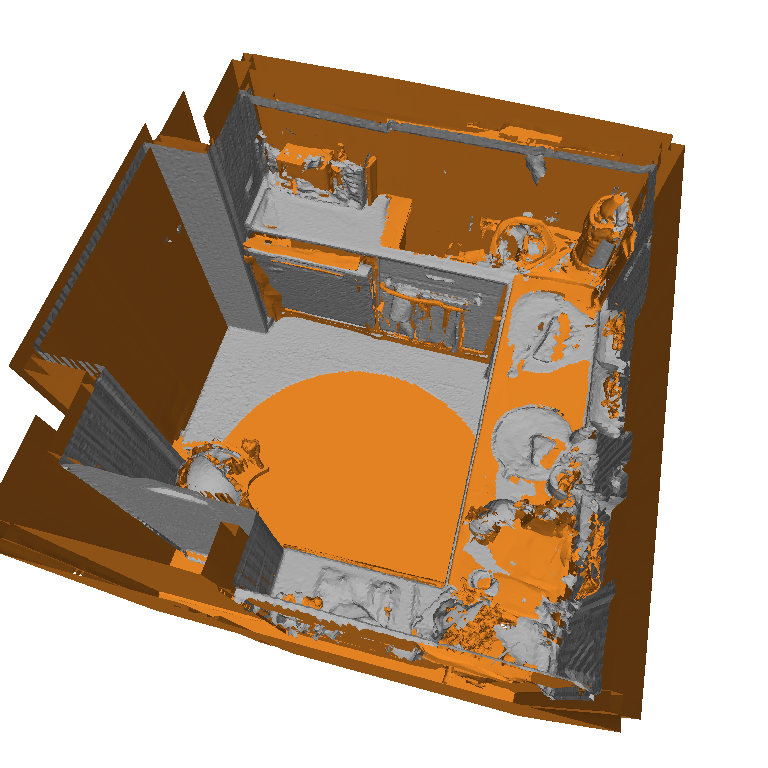}\hfill%
\includegraphics[width=0.325\linewidth]{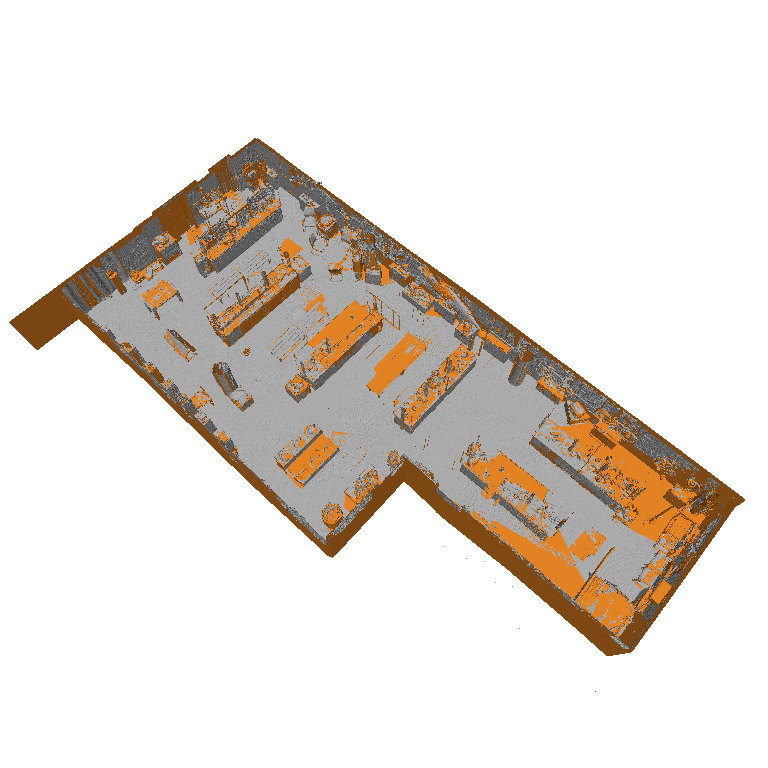}\hfill%
\includegraphics[width=0.325\linewidth]{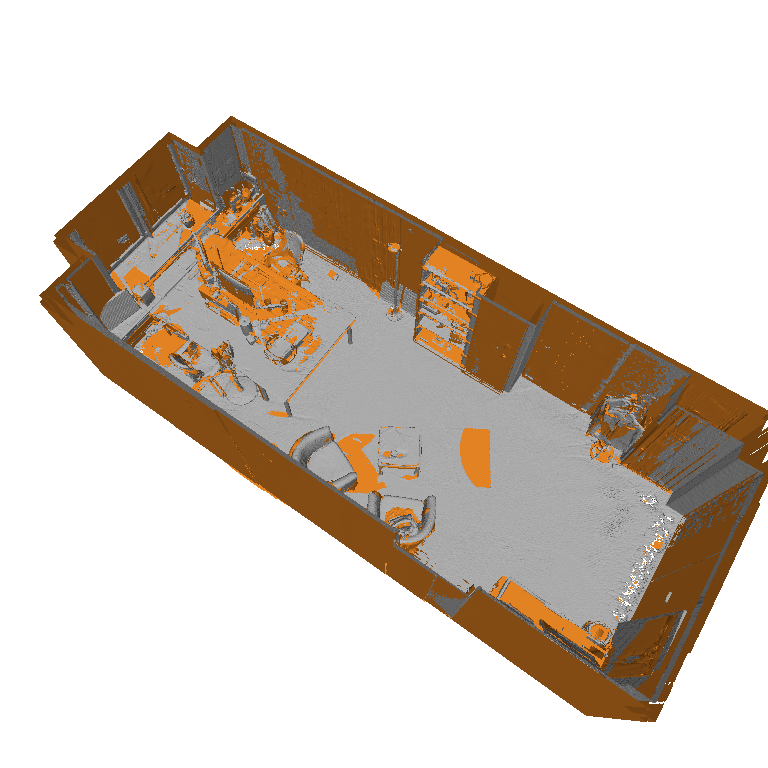}
\caption{\textbf{Completion from partial scans.} Input scans (top) and completed assemblies (bottom), without image conditioning. Gray denotes retained scan geometry; orange denotes generated additions in unknown regions.}
\label{fig:real_completion}
\end{figure}

\begin{table}[t]
\centering\small
\setlength{\tabcolsep}{5pt}
\caption{\textbf{PointNav in reconstructed scenes.} Results with a frozen depth agent. Unpl. denotes unplaceable episodes; IoU measures navigable-area overlap with the scan.}
\label{tab:nav}
\begin{tabular}{l cccc}
\toprule
World & SR $\uparrow$ & SPL $\uparrow$ & Unpl. $\downarrow$ & IoU $\uparrow$ \\
\midrule
Laser scan & 93.2 & 87.7 & -- & -- \\
Complete3D, 8 views & 89.2 & 86.2 & 7.4\% & 0.764 \\
Complete3D, 32 views & \textbf{95.4} & \textbf{91.8} & \textbf{2.9\%} & \textbf{0.801} \\
\bottomrule
\end{tabular}
\end{table}

\begin{figure}[t]
\centering
{\footnotesize\makebox[\linewidth]{Laser scan\hfill Complete3D, 32 views}}\\[1pt]
\includegraphics[width=0.92\linewidth, trim=15 102 10 34, clip]{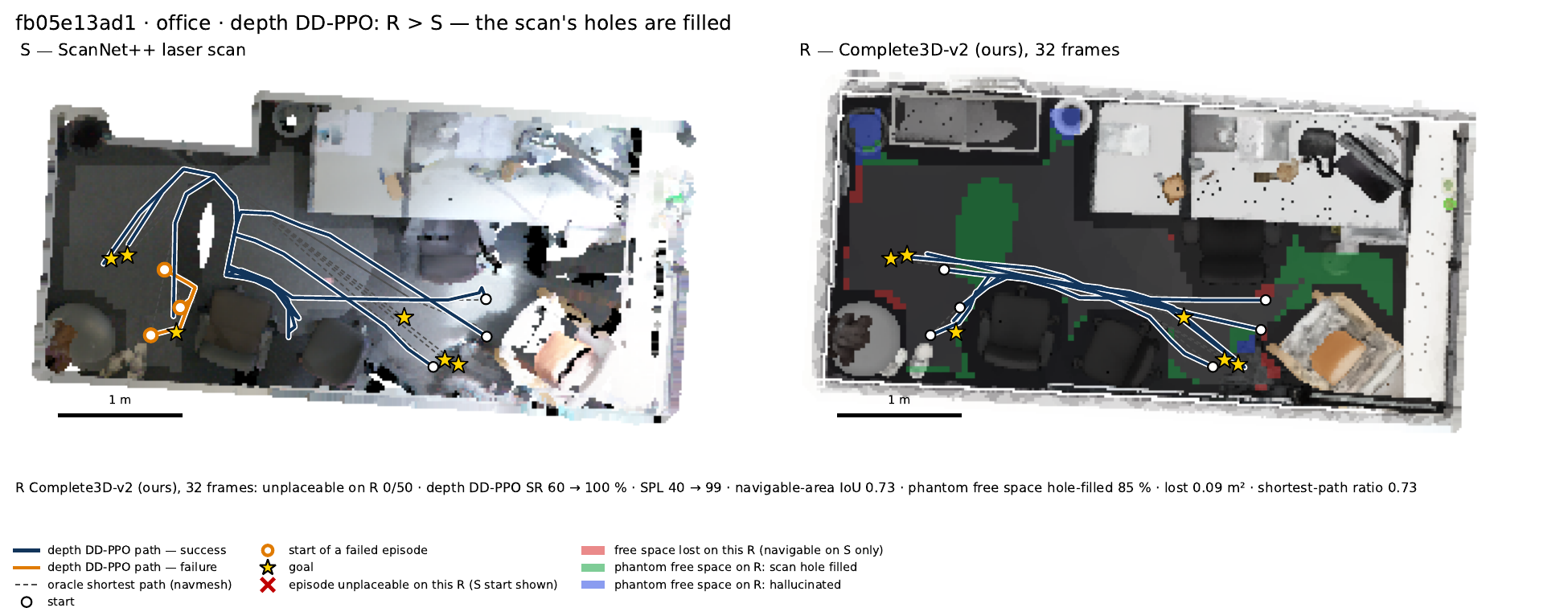}\\[2pt]
\includegraphics[width=0.92\linewidth, trim=15 96 10 34, clip]{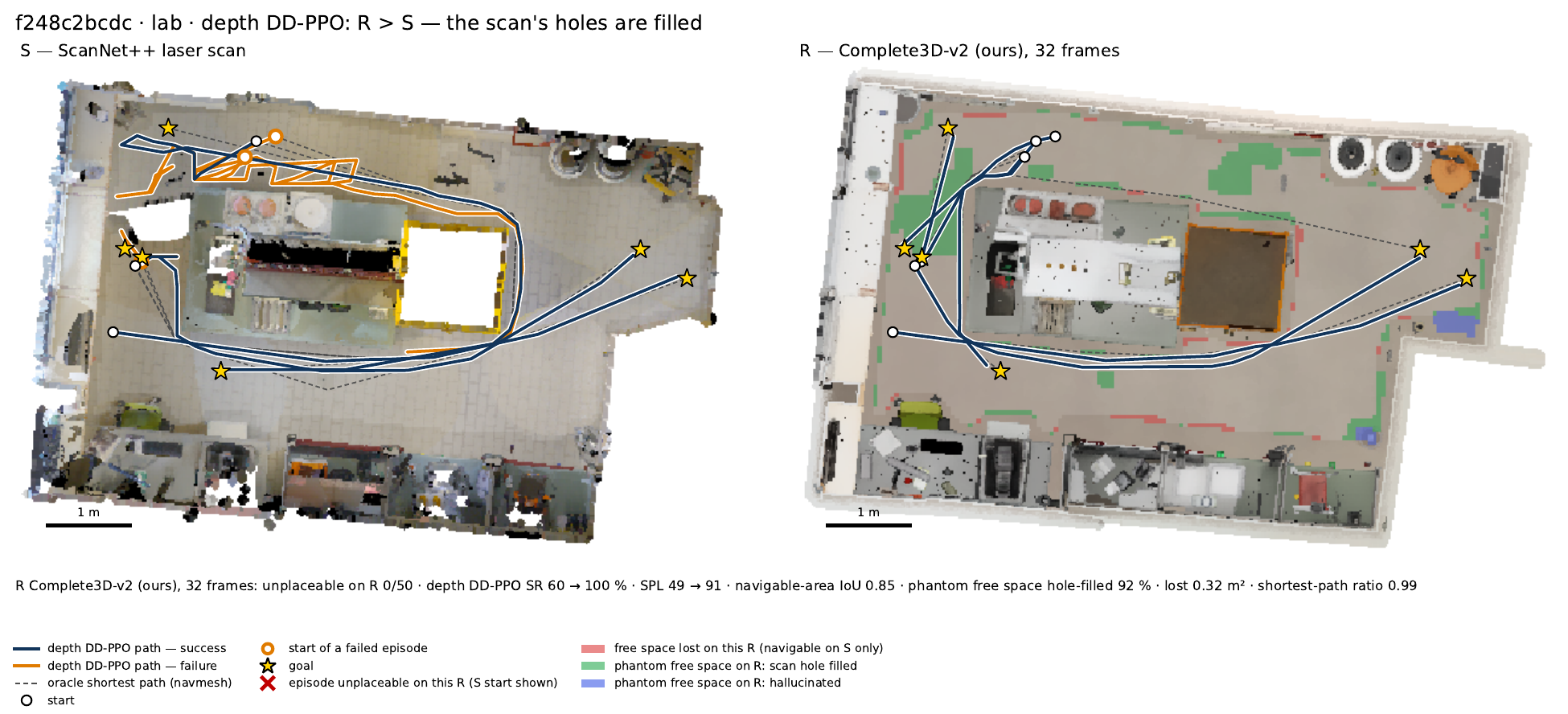}\\[2pt]
\includegraphics[width=0.92\linewidth, trim=15 96 10 34, clip]{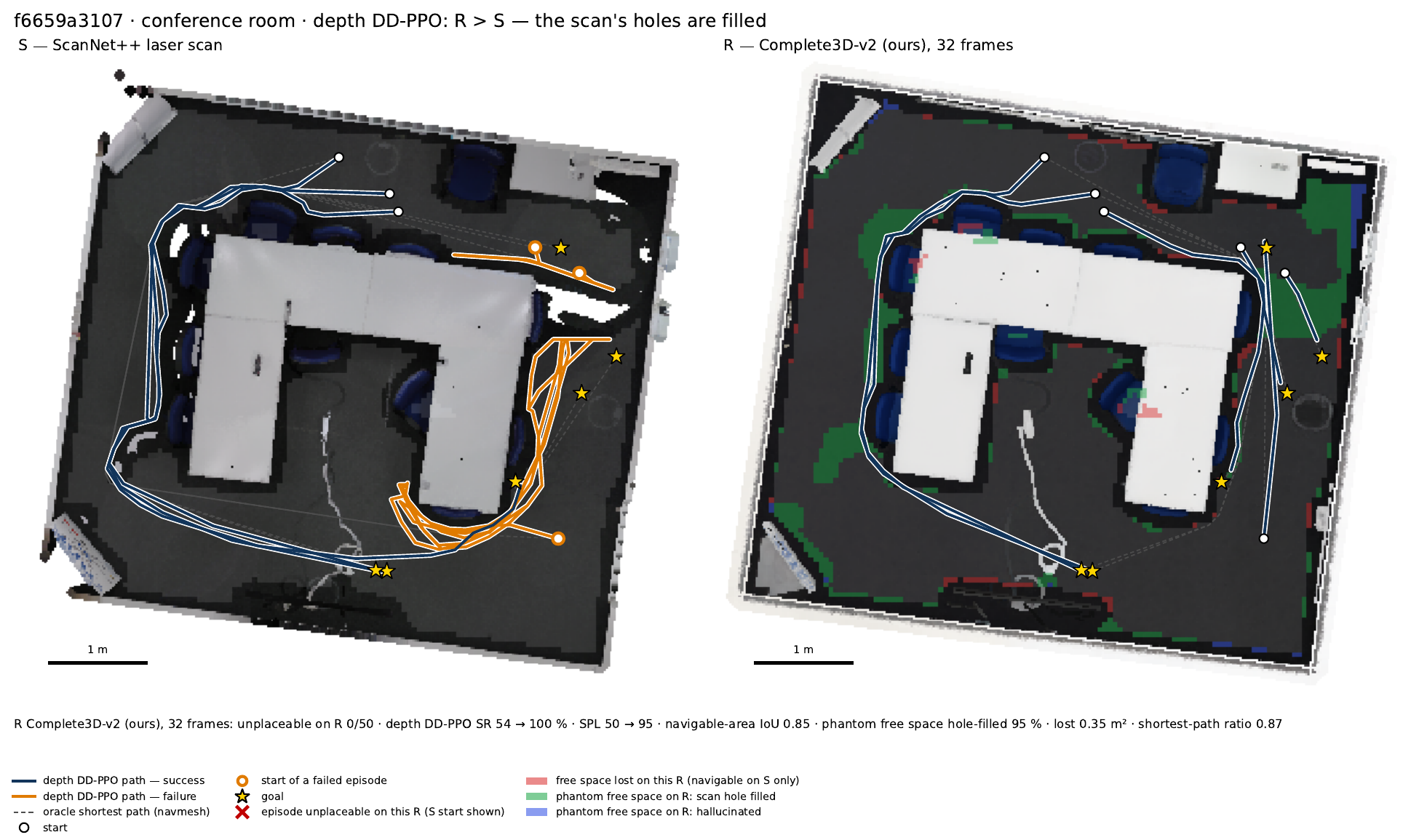}
\caption{\textbf{Navigation examples.} The same episodes on reference scans and reconstructed scenes. Blue and orange trajectories indicate success and failure; circles and stars mark starts and goals.}
\label{fig:nav}
\end{figure}

\subsection{Ablation studies}
\label{sec:ablation}
% \weikai{Report ablations (and matching qualitative comparisons) at both 8 and 32 input views; the current ablation tables use a single view setting.}

\noindent\textbf{Effect of multi-modal guidance.}
Table~\ref{tab:ablation}(a) shows that combining images and points improves all metrics over either modality alone, supporting the complementary roles of visual context and explicit geometric constraints.
Adding oracle layouts further improves both observed- and unobserved-region F-scores, with all three modalities achieving the best results.
Their larger benefit without images suggests that coarse spatial guidance helps compensate for missing visual context.

\noindent\textbf{Effect of observation-preserving learning.}
With downstream geometry and material generators fixed, structure preservation reduces CD from 0.0854 to 0.0830 and improves both regional F-scores (Table~\ref{tab:ablation}(b)).
These results suggest that decoded-space supervision preserves observed structure without compromising completion: a more faithful structural scaffold may also provide better context for inferring missing geometry.

\noindent\textbf{Effect of teacher--student adaptation.}
Teacher--student adaptation further reduces structure CD from 0.0830 to 0.0760 and improves both regional F-scores, suggesting that richer teacher observations provide useful completion targets for sparse real captures.
With cached structure outputs fixed, adapting the geometry and material stages yields further geometric improvements, while the fully adapted pipeline achieves the best reported appearance scores.
These results support real-capture adaptation as a complement to preservation learning.

% Preamble: \usepackage{booktabs,multirow,amssymb,graphicx}

\section{Downstream applications}
\label{sec:application}

We evaluate whether the reconstructed scenes support point-goal navigation ~\cite{anderson2018evaluation, ZhaoICCV2021} in Habitat ~\cite{savva2019habitat} using a frozen DD-PPO depth agent ~\cite{wijmans2019dd}.
We sample 50 episodes per scene on the reference scans and transfer their endpoints to each reconstruction within a 0.25\,m tolerance.
Evaluation covers 120 scenes and 6,000 episodes, with unplaceable or disconnected episodes counted as failures.
All worlds use identical export and navmesh settings; further details are provided in the supplementary material.

As shown in Table~\ref{tab:nav}, reconstructions from eight views support navigation with an SR of 89.2\% and SPL of 86.2, compared with 93.2\% and 87.7 on the scans.
With 32 views, SR and SPL reach 95.4\% and 91.8, while the unplaceable rate falls from 7.4\% to 2.9\%.
These results demonstrate the utility of the reconstructed scenes as navigation environments.
Figure~\ref{fig:nav} illustrates representative episodes.

\section{Conclusion}
\label{sec:conclusion}

We presented Complete3D, a multi-modal framework for reconstructing and completing indoor scenes from partial observations.
Our method combines spatial evidence conditioning with decoded-space preservation objectives to encourage agreement with observed surfaces and free space while completing unknown regions.
Privileged teacher--student learning further adapts the model to real captures without treating incomplete scans as complete targets.
Experiments on synthetic and real-world datasets demonstrate improvements in both observed-region fidelity and unobserved-region completion, while navigation experiments illustrate the utility of the reconstructed environments.
Preserving fine geometric details and appearance under noisy, sparse observations remains an important direction for future work.

\section{LLM usage statement}
% \TODO{This part is required.}
We used Anthropic's Claude Code to assist with method implementation, data processing, and visualization. OpenAI's ChatGPT was used for grammar checking, language polishing, and improving the clarity and readability of the manuscript.
The authors reviewed all AI-assisted content and take full responsibility for the scientific content, code, experimental results, references, and conclusions.

\clearpage
\endgroup
{
    \small
    \bibliographystyle{ieeenat_fullname}
    \bibliography{main}
}

\clearpage
\setcounter{page}{1}
\maketitlesupplementary
\appendix

\newsavebox{\cThreeDSuppTable}
\newenvironment{cThreeDSuppFitTable}
  {\begin{lrbox}{\cThreeDSuppTable}}
  {\end{lrbox}\ifdim\wd\cThreeDSuppTable>\linewidth
     \resizebox{\linewidth}{!}{\usebox{\cThreeDSuppTable}}%
   \else\usebox{\cThreeDSuppTable}\fi}

We provide additional details on the datasets, implementation, and evaluation protocol in Sec.~\ref{app:implementation},  visualizations and quantitative results in Sec.~\ref{app:additional-results}, and a discussion of limitations and failure cases in Sec.~\ref{app:limitations}.

\section{Experimental Details}
\label{app:implementation}

\subsection{Datasets and Input Preparation}
\label{app:data}

We sample three randomly rotated chunks per room from 5{,}000 SAGE-10k rooms~\cite{xia2026sage}, retaining 14{,}621 chunks with complete geometry and materials. The HSSD training split~\cite{khanna2024hssd} contains 125 houses, which we   yield 1{,}180 rooms and 3{,}501 chunks under the same sampling procedure. For real-capture adaptation, we use 654 ScanNet++ training scenes~\cite{yeshwanthliu2023scannetpp}. After filtering, 5{,}261 chunks provide structure targets and 3{,}587 provide geometry targets. Projected photographs provide colour supervision for 3{,}942 real chunks. All ScanNet++ validation scenes are held out during training.

We evaluate on the official 50-scene ScanNet++ validation split and 17 single-storey Replica scenes~\cite{straub2019replica}. On ScanNet++, we sample evenly spaced DSLR frames from the ordered training views that see the scene chunks and reserve the official test frames for rendering metrics. On Replica, we render views along a Habitat trajectory~\cite{savva2019habitat}. The eight-view setting takes every third frame from 24 camera stations. The 32-view setting adds 24 input stations and uses the same 16 held-out views.

For estimated points clouds, we unproject VGGT-$\Omega$ depth~\cite{wang2026vggtomega}, align predicted camera centres to the provided poses with a similarity transform, and retain points with confidence at least 1.5. For point cloud priors, we render noiseless depth from the reference mesh at the same cameras. This gives an idealized depth input with the same view coverage. The scan-only experiment in Sec.~\ref{app:real-scans} uses actual laser returns. In layout-conditioned experiments, we use annotated oriented object boxes with footprints of at least 0.05\,m$^2$, excluding walls, floors, ceilings, and doors.

\subsection{Implementation Details}
\label{app:training}

\noindent\textbf{Multimodal conditioning.}
\label{app:conditioning}
Complete3D uses a dense $16^3$ latent grid for structure and sparse $32^3$ grids for geometry and material. A frozen DINOv3 encoder~\cite{simeoni2025dinov3} provides image features, which we project into each chunk and aggregate across posed views following ~\cite{schmid2026genrecon}. For each point, its endpoint marks an occupied cell on a $64^3$ grid. The ray from its camera or scanner origin marks free space up to half a cell before the hit. We carve rays across chunk boundaries and give occupied cells precedence. Reliability is $\min(n/4,1)$ for a cell containing $n$ points, one for a free cell, and zero for an unknown cell.

We encode point occupancy and rasterized box faces through separate input convolutions followed by a shared structure encoder. A zero-initialized projection combines these features with reliability and free space and adds them to the image grid at the structure stage. The geometry stage gathers the corresponding features at active latent cells. The released material stage uses projected image features. The color-preservation variant also receives projected color and its visibility mask.

\noindent\textbf{Observation-preserving learning.}
\label{app:preservation}
We decode the predicted clean latent through the frozen decoder. For structure, we supervise occupancy in cells marked as surface or free by the input rays. For geometry, we supervise edge crossings in observed cells and vertex positions at reference crossings. A predicted voxel with no corresponding reference voxel receives a no-crossing target. Both stages use complete synthetic scenes as references and weight samples in proportion to $\max(0,1-t/t_{\max})$. The geometry loss also weights sensor and estimated points by 1.0 and 0.3, respectively. For material, real photographs supervise base colour at observed surface cells more than two voxels from a hole boundary. We apply this term below the noise cutoff and learn the full material latent by flow matching on synthetic scenes. Table~\ref{tab:supp-pres} gives the stage-specific settings.

\begin{table}[!htb]
\centering
\footnotesize
\setlength{\tabcolsep}{3pt}
\caption{\textbf{Preservation terms.} Decoded quantity, target, and settings of Eq.~\eqref{eq:pres} at each stage. Syn.: synthetic chunks; Real: real chunks.}
\label{tab:supp-pres}
\begin{cThreeDSuppFitTable}\begin{tabular}{l lll}
\toprule
 & Structure & Geometry & Material \\
\midrule
Decoded & occupancy & crossings, vertex & base colour \\
Target & reference decode & reference decode & captured colour \\
$\ell$ & BCE & BCE + $L_1$ & $L_1$ \\
$\lambda$ & 1.0 & 0.1 & 1.0 \\
$t_{\max}$ & 0.75 & 0.5 & 0.75 \\
Applied on & Syn. + Real & Syn. + Real & Real \\
\bottomrule
\end{tabular}\end{cThreeDSuppFitTable}
\end{table}

\noindent\textbf{Real-capture adaptation.}
\label{app:adaptation}
For each real training chunk, the synthetic-trained teacher predicts structure and geometry latents from 32 DSLR views, the full laser scan, and oracle layouts. We retain structure targets with at least 500 occupied scan cells and one-cell precision and recall of at least 0.90 and 0.85. Geometry targets must additionally reach 0.75 precision and 0.85 recall at 5\,cm and an F-score of 0.40 at 2\,cm, with at least 5{,}000 scan points and at most 8\% of the predicted surface in observed free space. Each student starts from its teacher and trains on equal proportions of synthetic and accepted real chunks. On real chunks, the student receives sparser observations and learns the accepted teacher latent by flow matching. On synthetic chunks, it retains both flow matching and preservation supervision.

\noindent\textbf{Optimization and sampling.}
\label{app:inference}
Starting from the released GenRecon checkpoints, we train rank-8 attention adapters, the multi-view aggregation and projection layers, and the evidence encoders. We use AdamW with a global batch size of 16 over four GPUs, learning rates of $3\times10^{-5}$ for the adapters and structure evidence encoder and $10^{-4}$ for the remaining trainable layers. Each stage trains for 20k updates. Structure and geometry adaptation adds 10k updates. During training, we sample one to 16 views and vary the available modalities per chunk. We perturb estimated points along their viewing rays and vary layout box position, extent, and yaw.

At inference, each cubic chunk spans 1.11 times the room height and overlaps its neighbours by at least one quarter of its width. We share noise and average latents in overlapping cells after each of 12 Euler steps per stage. Structure and geometry use guidance scale 7.5 over $t\in[0.6,1]$. Reconstruction takes 2.6--2.7 minutes per scene on one NVIDIA L40S, excluding model loading and point estimation.

\subsection{Evaluation Protocol}
\label{app:evaluation}

All methods receive the same input frames and camera poses. We fuse the depth predictions of DA3, VGGT-$\Omega$, LingBot-Map, and Murre with a TSDF using 1\,cm voxels, a 4\,cm truncation distance, and a 10\,m depth limit. GenRecon uses its released checkpoints and the same sampler settings as Complete3D. 

\noindent\textbf{3D metrics.}\label{app:metrics}
We cull predicted faces to a 15\,cm envelope around the reference and sample 200k points by surface area from each mesh. Chamfer distance (CD) averages the two directional mean nearest-neighbour distances. F@10 is the harmonic mean of precision and recall at 10\,cm. Normal consistency averages the absolute cosine between matched normals in both directions, assigning zero to pairs farther than 20\,cm apart. We compute metrics in the scene coordinate frame and average over scenes.

A reference sample is observed if it projects into an input view and its depth is within 2\,cm of the first surface along that ray. Each predicted sample inherits the label of its nearest reference sample. This gives every method the same visibility partition, including those that receive additional point or layout inputs. At eight views, 74.9\% of the ScanNet++ reference surface and 66.9\% of the Replica reference surface are observed. Within each region, precision uses predicted samples and recall uses reference samples.

\noindent\textbf{2D metrics.}
We render the predicted and reference meshes from held-out views at half the native resolution. Completeness is the fraction of valid reference pixels covered by the prediction. On pixels valid in both renders, we report depth RMSE, absolute relative depth error (AbsRel), and mean angular error between surface normals. We additionally report LPIPS and CLIP similarity on the rendered depth and normal maps.

For the material ablation, we hold geometry fixed and compare rendered colour with held-out photographs. We report PSNR and SSIM on observed pixels, LPIPS and FID in generated regions, and PSNR within an eight-pixel band on either side of the visibility boundary. Table~\ref{tab:supp-appearance} reports observed-region PSNR and SSIM both before and after per-scene colour calibration. The main reconstruction benchmarks use the released material stage.

\begin{table}[!htb]
\centering
\footnotesize
\setlength{\tabcolsep}{2.5pt}
\caption{\textbf{Material-stage preservation at fixed geometry.} ScanNet++, 8 views. Obs.: observed pixels, without colour calibration (calibrated values in parentheses); Seam: boundary band; Gen.: generated pixels. Cond.: observed-colour conditioning; Pres.: preservation term.}
\label{tab:supp-appearance}
\begin{cThreeDSuppFitTable}\begin{tabular}{cc cc c cc}
\toprule
 & & \multicolumn{2}{c}{Obs.} & Seam & \multicolumn{2}{c}{Gen.} \\
\cmidrule(lr){3-4}\cmidrule(lr){5-5}\cmidrule(lr){6-7}
Cond. & Pres. & PSNR $\uparrow$ & SSIM $\uparrow$ & PSNR $\uparrow$ & LPIPS $\downarrow$ & FID $\downarrow$ \\
\midrule
$\times$ & $\times$ & 12.02 (15.75) & 0.687 (0.745) & 10.38 & 0.573 & 96.8 \\ % src: results/d45_armB20k_val.md row "stock | raw": obs PSNR raw 12.02 / cal 15.75, obs SSIM raw 0.687 / cal 0.745, seam PSNR raw 10.38, gen LPIPS raw 0.573, FID 96.77
$\checkmark$ & $\times$ & 11.95 (15.86) & 0.690 (0.748) & 10.42 & 0.570 & 96.2 \\ % src: same, row "arm A | raw": 11.95 / 15.86, 0.690 / 0.748, 10.42, 0.570, 96.20
$\checkmark$ & $\checkmark$ & \textbf{16.57} (\textbf{18.29}) & \textbf{0.761} (\textbf{0.777}) & \textbf{13.99} & \textbf{0.514} & 96.5 \\ % src: same, row "arm B 20k | raw": 16.57 / 18.29, 0.761 / 0.777, 13.99, 0.514, 96.52
\bottomrule
\end{tabular}\end{cThreeDSuppFitTable}
\end{table}

\section{Additional Results}
\label{app:additional-results}

\subsection{Effect of Input Coverage and Point Cloud Source}
\label{app:input-conditions}

\begin{figure*}[!tp]
\centering
\includegraphics[width=\textwidth]{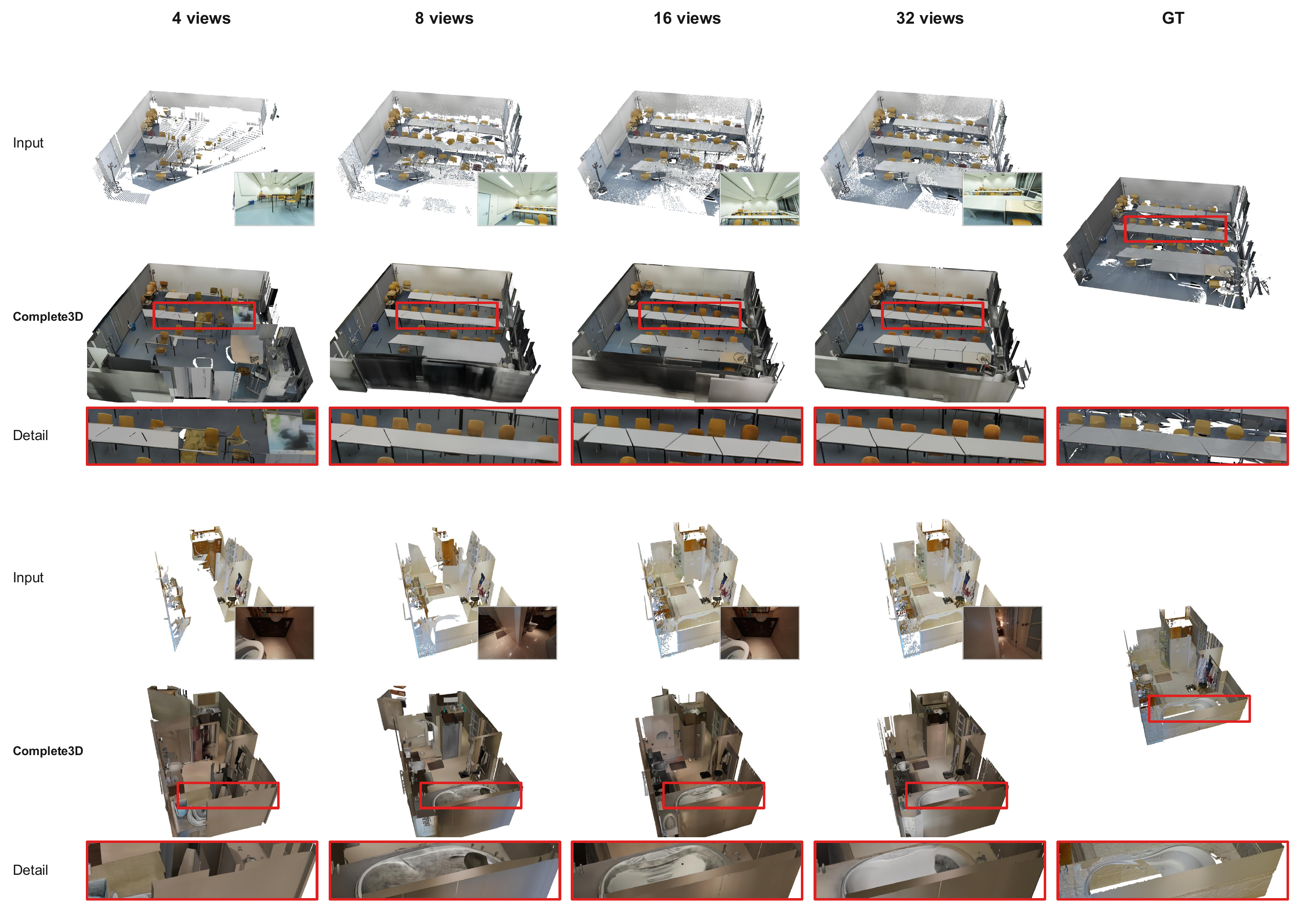}
\caption{\textbf{Effect of input coverage on scene completion.} For each scene, the first four columns show the input observations and Complete3D reconstructions from 4, 8, 16, and 32 views. The rightmost column shows the reference mesh from the same viewpoint. The detail rows enlarge the regions outlined in red, highlighting the tables and chairs in the first scene and the basin in the second.}
\label{fig:supp-conditions}
\end{figure*}

Table~\ref{tab:supp-views} compares reconstruction quality on ScanNet++ with 4, 8, 16, and 32 input views. Both Complete3D variants achieve lower Chamfer distance (CD) than GenRecon and VGGT-$\Omega$ at every view count.

\begin{table}[!htb]
\centering
\footnotesize
\setlength{\tabcolsep}{3.5pt}
\caption{\textbf{Effect of input coverage on ScanNet++.} Chamfer distance in meters for reconstructions from 4, 8, 16, and 32 input views. Lower is better.}
\label{tab:supp-views}
\begin{cThreeDSuppFitTable}
\begin{tabular}{l cccc}
\toprule
Method & 4 views & 8 views & 16 views & 32 views \\
\midrule
VGGT-$\Omega$ & 0.1935 & 0.1192 & 0.0831 & 0.0775 \\ % src: results/paper_tab_views_val50.md
GenRecon & 0.1149 & 0.0916 & 0.0822 & 0.0772 \\ % src: same
\textbf{Complete3D (Esti.)} & 0.1020 & 0.0754 & 0.0740 & 0.0686 \\
\textbf{Complete3D (P.C. Prior)} & \textbf{0.0842} & \textbf{0.0626} & \textbf{0.0617} & \textbf{0.0604} \\
\bottomrule
\end{tabular}
\end{cThreeDSuppFitTable}
\end{table}

\begin{table*}[!tp]
\centering
\footnotesize
\setlength{\tabcolsep}{5pt}
\caption{\textbf{Scene reconstruction from 32 views.} We follow the protocol of Table~\ref{tab:recon}(a) and compare methods on the scenes that all methods reconstruct within each dataset. Best results are bold and second-best results are underlined.}
\label{tab:recon32}
\begin{cThreeDSuppFitTable}
\begin{tabular}{l cccccc c cccccc}
\toprule
& \multicolumn{6}{c}{ScanNet++} & & \multicolumn{6}{c}{Replica} \\
\cmidrule{2-7}\cmidrule{9-14}
Method & CD $\downarrow$ & F@10 $\uparrow$ & NC $\uparrow$ & Compl. $\uparrow$ & D-RMSE $\downarrow$ & N-Ang. $\downarrow$ & & CD $\downarrow$ & F@10 $\uparrow$ & NC $\uparrow$ & Compl. $\uparrow$ & D-RMSE $\downarrow$ & N-Ang. $\downarrow$ \\
\midrule
DA3 & 0.1002 & 0.666 & 0.671 & 0.969 & 0.377 & 30.28 & & 0.0610 & \textbf{0.908} & 0.818 & 0.991 & 0.262 & 15.04 \\
VGGT-$\Omega$ & 0.0781 & 0.769 & 0.721 & 0.968 & 0.336 & 29.25 & & 0.0684 & \underline{0.887} & 0.772 & 0.989 & 0.299 & 19.34 \\
LingBot-Map & 0.1158 & 0.577 & 0.630 & 0.965 & 0.423 & 33.30 & & 0.0900 & 0.777 & 0.707 & 0.984 & 0.359 & 26.33 \\
Murre & \underline{0.0666} & 0.838 & 0.695 & 0.956 & 0.448 & 33.91 & & 0.0781 & 0.847 & 0.717 & 0.982 & 0.386 & 27.21 \\
GenRecon & 0.0784 & 0.851 & 0.803 & \textbf{0.988} & 0.215 & 14.58 & & 0.0891 & 0.800 & 0.799 & 0.981 & 0.240 & 11.06 \\
\textbf{Complete3D (Esti.)} & 0.0686 & \underline{0.888} & \underline{0.804} & 0.985 & \underline{0.188} & \underline{14.09} & & \underline{0.0523} & 0.875 & \underline{0.844} & \underline{0.992} & \underline{0.162} & \underline{9.37} \\
\textbf{Complete3D (P.C. Prior)} & \textbf{0.0604} & \textbf{0.897} & \textbf{0.826} & \underline{0.987} & \textbf{0.144} & \textbf{11.52} & & \textbf{0.0452} & 0.886 & \textbf{0.868} & \textbf{0.995} & \textbf{0.127} & \textbf{8.00} \\
\bottomrule
\end{tabular}
\end{cThreeDSuppFitTable}
\end{table*}

\newpage

\begin{table*}[!tp]
\centering
\footnotesize
\setlength{\tabcolsep}{4pt}
\caption{\textbf{Additional metrics on ScanNet++ with 8 input views.} We report overall 3D precision and recall at 10\,cm, 2D metrics on rendered depth (D) and normals (N), and regional precision and recall at the indicated thresholds (in cm). Murre is evaluated on the 36 scenes it reconstructs. Dashes indicate unavailable results on the paired region split. Best results are bold and second-best results are underlined.}
\label{tab:supp-metrics8}
\begin{cThreeDSuppFitTable}
\begin{tabular}{@{}l cc @{\hspace{10pt}} ccccc @{\hspace{10pt}} ccc @{\hspace{10pt}} cc@{}}
\toprule
& \multicolumn{2}{c}{3D} & \multicolumn{5}{c}{2D} & \multicolumn{3}{c}{Observed} & \multicolumn{2}{c}{Unobserved} \\
\cmidrule(lr){2-3}\cmidrule(lr){4-8}\cmidrule(lr){9-11}\cmidrule(lr){12-13}
Method & P $\uparrow$ & R $\uparrow$ & AbsRel $\downarrow$ & LPIPS-D $\downarrow$ & CLIP-D $\uparrow$ & LPIPS-N $\downarrow$ & CLIP-N $\uparrow$ & P@2 $\uparrow$ & P@5 $\uparrow$ & P@10 $\uparrow$ & R@5 $\uparrow$ & R@10 $\uparrow$ \\
\midrule
DA3 & 0.780 & 0.614 & 0.2145 & 0.513 & 0.891 & 0.666 & 0.886 & 0.242 & 0.509 & 0.775 & 0.178 & 0.346 \\
VGGT-$\Omega$ & 0.773 & 0.633 & 0.2132 & 0.524 & 0.876 & 0.675 & 0.873 & 0.201 & 0.468 & 0.768 & 0.171 & 0.342 \\
LingBot-Map & 0.689 & 0.507 & 0.2950 & 0.550 & 0.885 & 0.695 & 0.873 & 0.141 & 0.350 & 0.678 & 0.155 & 0.321 \\
Murre & 0.788 & 0.531 & 0.3158 & 0.600 & 0.857 & 0.763 & 0.856 & -- & -- & -- & -- & -- \\
GenRecon & 0.784 & 0.814 & 0.1509 & 0.350 & 0.923 & 0.406 & 0.927 & 0.213 & 0.533 & 0.799 & 0.576 & 0.797 \\
\textbf{Complete3D (Esti.)} & \underline{0.821} & \underline{0.905} & \underline{0.1137} & \underline{0.345} & \underline{0.928} & \underline{0.390} & \underline{0.928} & \underline{0.295} & \underline{0.617} & \underline{0.833} & \underline{0.669} & \underline{0.868} \\
\textbf{Complete3D (P.C. Prior)} & \textbf{0.829} & \textbf{0.958} & \textbf{0.0600} & \textbf{0.300} & \textbf{0.930} & \textbf{0.339} & \textbf{0.932} & \textbf{0.493} & \textbf{0.733} & \textbf{0.840} & \textbf{0.796} & \textbf{0.918} \\
\bottomrule
\end{tabular}
\end{cThreeDSuppFitTable}
\end{table*}

Figure~\ref{fig:supp-conditions} illustrates how additional views help resolve local geometry. With four views, Complete3D already recovers the overall layout of both rooms. As coverage increases, the arrangement of tables and chairs in the first scene more closely matches the reference, and the curved rim of the basin in the second scene becomes more distinct. In the full 32-view comparison, both variants also achieve lower CD, depth RMSE, and normal angular error than GenRecon on ScanNet++ and Replica (Table~\ref{tab:recon32}).

At each view count, replacing image-estimated points with points obtained from reference depth lowers CD. The reduction is largest at four views (1.78\,cm) and smallest at 32 views (0.82\,cm), suggesting that accurate point observations are particularly valuable under sparse coverage. The regional metrics show how the point source affects both reconstruction and completion. On ScanNet++ with eight views, the depth prior raises observed-region precision at 2\,cm from 0.295 to 0.493 and unobserved-region recall at 5\,cm from 0.669 to 0.796 (Table~\ref{tab:supp-metrics8}). More accurate point observations thus help Complete3D preserve captured surfaces while recovering more of the geometry beyond the input coverage.

\subsection{Completion from Real Partial Scans}
\label{app:real-scans}

We also test completion from laser measurements alone. For each ScanNet++ scene, we keep the first half of its scanner stations, subsample their returns on a 1.1\,cm grid, and use the station positions as ray origins. This leaves gaps determined by where the scanner was placed and which surfaces it could see. The generator receives the partial point cloud without RGB images.

Figure~\ref{fig:real_completion} shows the partial scan and the observation-preserving assembly for three rooms. To construct the assembly, we retain the measured surface and add selected faces from the raw generated mesh. We discard a generated vertex if it falls in a ray-carved free-space cell of width 2\,cm or lies within 3\,cm of a scan point. A face is added only if all three vertices survive. In the figure, gray shows the retained scan and orange shows the generated additions. The gray regions therefore reflect preservation by the assembly step. The eight-view benchmark in Table~\ref{tab:supp-metrics8} measures the regional fidelity of the raw generated meshes.

% % Confirm checkpoint and show input, raw mesh, assembly, and reference.
% \IfFileExists{assets/supp/partial_scans.pdf}{%
% \begin{figure*}[t]
% \centering
% \includegraphics[width=\textwidth]{assets/supp/partial_scans.pdf}
% \caption{\textbf{Completion from partial laser scans.} The raw mesh shows the generator output. The assembly retains measured surfaces and adds generated geometry in unknown regions.}
% \label{fig:supp-scan}
% \end{figure*}
% }{}

\subsection{Navigation in Reconstructed Scenes}
\label{app:navigation-results}

\paragraph{Evaluation protocol.}
We evaluate the same frozen Gibson-trained DD-PPO depth agent~\cite{wijmans2020ddppo,xia2018gibson} in Habitat on each ScanNet++ laser scan and its Complete3D reconstruction. We remove ceilings and build both navigation meshes with the same settings. For this experiment, Complete3D uses estimated point clouds, the structure checkpoint trained on synthetic scenes, and the released geometry and material generators. Of 137 candidate scenes, 120 support paired evaluation. Sixteen scans yield no floor-level episodes, and one scene lacks an eight-view reconstruction.

We sample 50 same-floor point-goal episodes per scan and transfer their start and goal positions to the reconstructed navigation mesh. An episode is runnable if both endpoints snap to locations within 0.25\,m horizontally and 0.5\,m vertically and a navigable path connects them. The agent succeeds if it stops within 0.2\,m of the goal within 500 steps. Episodes that cannot be transferred receive zero success and SPL~\cite{anderson2018evaluation}. We compute SPL using the shortest path in the environment where the agent runs.

\paragraph{Effect of input coverage.}
Table~\ref{tab:supp-nav} separates two effects of input coverage: whether the reconstruction supports the original start--goal pair and whether the agent reaches the goal. Increasing the input from eight to 32 views reduces the number of episodes with invalid or disconnected endpoints from 445 to 172 out of 6{,}000. Success on runnable episodes also rises from 95.9\% to 98.3\%, bringing overall success from 89.2\% to 95.4\%. At 32 views, Complete3D and GenRecon both achieve an overall SPL of 91.8\%.

\begin{table}[!htb]
\centering
\footnotesize
\setlength{\tabcolsep}{4pt}
\caption{\textbf{Point-goal navigation on ScanNet++.} Scores are percentages. All includes all 6{,}000 episodes, with failed transfers scored as zero. Runnable includes only episodes whose endpoints can be placed and connected on the reconstruction. Oracle reports the success rate of a shortest-path follower over all episodes.}
\label{tab:supp-nav}
\begin{cThreeDSuppFitTable}
\begin{tabular}{l cc cc c}
\toprule
& \multicolumn{2}{c}{All} & \multicolumn{2}{c}{Runnable} & Oracle \\
\cmidrule(lr){2-3}\cmidrule(lr){4-5}\cmidrule(lr){6-6}
World & SR & SPL & SR & SPL & SR \\
\midrule
Laser scan           & 93.2 & 87.7 & --   & --   & --   \\
Complete3D, 8 views  & 89.2 & 86.2 & 95.9 & 92.5 & 92.6 \\
Complete3D, 32 views & 95.4 & 91.8 & 98.3 & 94.5 & 97.1 \\
\bottomrule
\end{tabular}
\end{cThreeDSuppFitTable}
\end{table}

\twocolumn[{
\centering
\includegraphics[width=\textwidth]{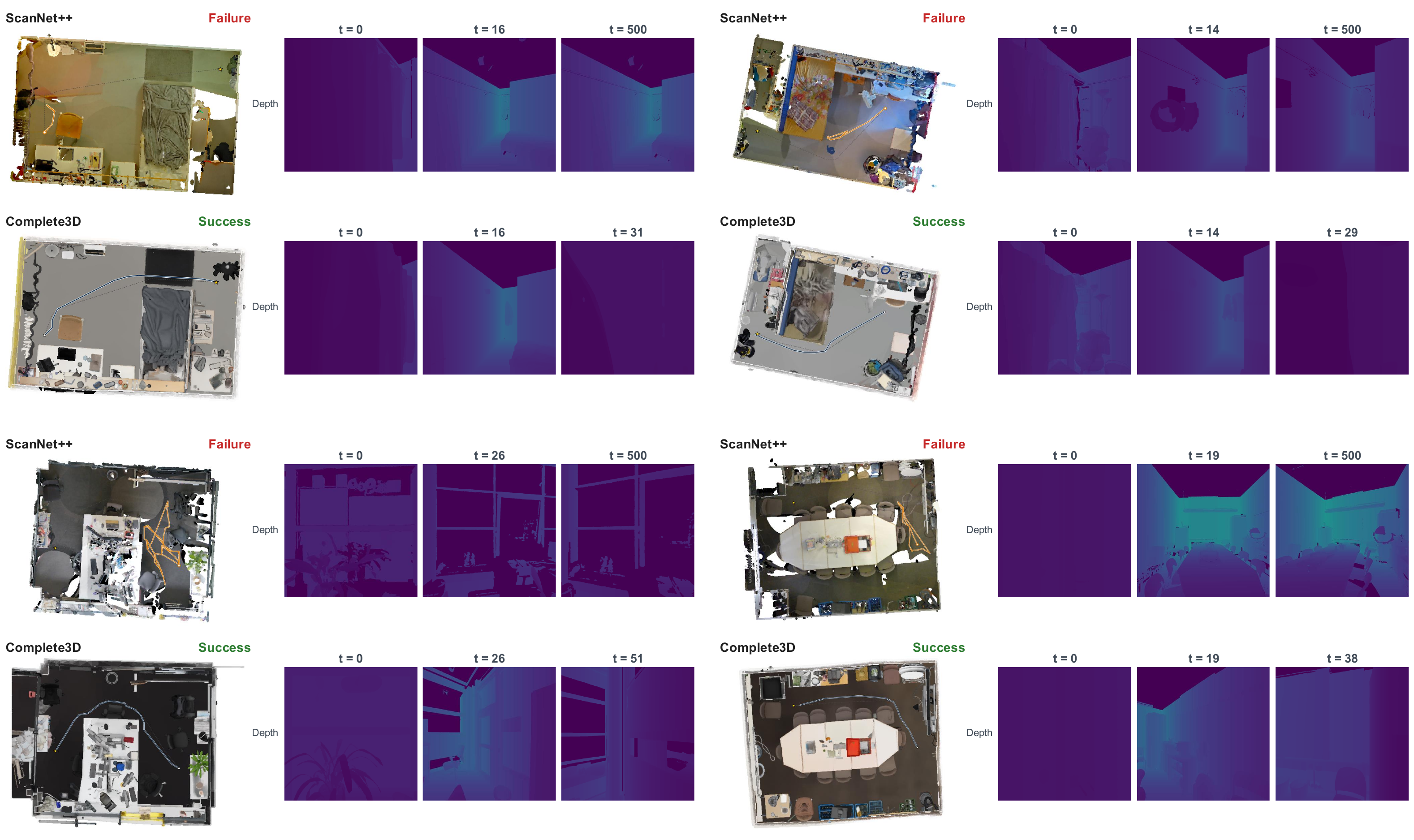}
\captionof{figure}{\textbf{Point-goal navigation on matched episodes.} Each panel shows one episode on the ScanNet++ laser scan (top) and its Complete3D reconstruction (bottom). The top-down views show the agent's trajectory and goal. The depth images show the agent's first-person observation at the start, an intermediate step, and the end of each rollout. After the trajectories diverge, images at the same step can show different viewpoints.}
\label{fig:supp-nav}
\par\medskip}]

\paragraph{Paired trajectories.}
Figure~\ref{fig:supp-nav} shows four episodes in which the agent reaches the 500-step limit on the scan but succeeds in the reconstruction in 29--51 steps. In the upper-left example, the agent makes little progress on the scan after step 16, and its depth observation at step 500 is nearly identical to that at step 16. In the reconstruction, it crosses the room and reaches the goal at step 31. In the lower-right example, the scan trajectory repeatedly doubles back beside the conference table. In the reconstruction, the agent follows the aisle around the table and reaches the goal at step 38.

\newpage

\section{Limitations and Failure Cases}
\label{app:limitations}

Complete3D relies on the spatial accuracy of its inputs. A depth or pose error can place a point on the wrong surface or carve free space through an object. Such errors matter most for thin structures, where a small displacement changes which cells contain the surface. The teacher can also produce doubled surfaces that survive scan-consistency filtering. Even with accurate observations, several room layouts may agree with the visible geometry, so a plausible completion can differ from the room that was captured.

Photographs constrain visible colour under the captured lighting, leaving material properties such as roughness and metallicity ambiguous. Our real-capture adaptation experiments use ScanNet++ training scenes. The navigation experiments test a frozen depth policy in simulation and leave transfer to physical robots open.

\IfFileExists{assets/supp/failure_cases.pdf}{%
\begin{figure*}[t]
\centering
\includegraphics[width=\textwidth]{assets/supp/failure_cases.pdf}
\caption{\textbf{Failure cases.} Input points and reference surfaces distinguish errors at measured structures from ambiguities in unseen regions.}
\label{fig:supp-failure}
\end{figure*}
}{}

\end{document}